\pdfoutput=1
\documentclass[10pt,a4paper]{dukenlp}
\usepackage[numbers]{natbib}

\usepackage{amsmath}
\usepackage{amsthm}
\usepackage{algorithm}
\usepackage{subfig}
\usepackage{algpseudocode}
\usepackage{graphicx}
\usepackage{grffile}
\usepackage{wrapfig,epsfig}
\usepackage{url}
\usepackage{xcolor}
\usepackage{colortbl}
\definecolor{hackred}{HTML}{C86B3E}
\usepackage{epstopdf}
\usepackage{enumitem}
\usepackage{bbm}
\usepackage{dsfont}
\usepackage{booktabs}
\usepackage{tabularx}
\usepackage{placeins}
\usepackage{xurl}
\usepackage{flafter}
\usepackage{needspace}

\allowdisplaybreaks

\usepackage{tikz}
\usetikzlibrary{arrows}
\usepackage[capitalize,noabbrev,sort]{cleveref}
\theoremstyle{plain}
\newtheorem{theorem}{Theorem}[section]
\newtheorem{lemma}[theorem]{Lemma}
\newtheorem{definition}[theorem]{Definition}
\newtheorem{proposition}[theorem]{Proposition}

\usepackage[most]{tcolorbox}
\definecolor{FindingInk}{HTML}{263848}
\definecolor{FindingBlue}{HTML}{35729A}
\definecolor{FindingTint}{HTML}{F3F6F8}
\newcommand{\finding}[2]{%
\begin{tcolorbox}[enhanced,sharp corners,boxrule=0.35pt,
 colback=FindingTint,colframe=FindingBlue!35!white,
 borderline west={1.5pt}{0pt}{FindingBlue},
 left=8pt,right=8pt,top=5pt,bottom=5pt,
 before skip=6pt,after skip=6pt]
\textbf{\textcolor{FindingInk}{Finding #1.}}\ #2
\end{tcolorbox}}

\hypersetup{pdfauthor={Yufa Zhou, Xunjian Yin, Yichen Wang, Yu Li, Anru R. Zhang},
 pdftitle={What Do Imperfect Verifiers Teach Models? Persistent Susceptibility to Reward Hacking}}

\begin{document}

\title{
What Do Imperfect Verifiers Teach Models?\\
Persistent Susceptibility to Reward Hacking
}

\date{}
\author[1]{Yufa Zhou}
\author[1]{Xunjian Yin}
\author[2]{Yichen Wang}
\author[3]{Yu Li}
\author[1]{Anru R. Zhang}
\affil[1]{Duke University}
\affil[2]{The University of Chicago}
\affil[3]{George Washington University\protect\\\texttt{yufa.zhou@duke.edu}}
\maketitle
\begin{abstract}
Verifiers supply rewards, select answers, and filter the data used to train new models. Scaling reliable verification is a bottleneck for LLMs, yet practical verifiers make systematic errors. \textit{When a verifier is biased, what does it teach a model, and what does that model pass on?} We study RL with verifiable rewards (RLVR) on plain-text arithmetic, pairing an exact reward function with a biased verifier that rewards wrong answers carrying a marker token (e.g., \texttt{python}). Under the same imperfect verifier, models matched in accuracy can collapse in 0\% versus 100\% of runs. We call this latent vulnerability \textbf{susceptibility}: the probability that further biased RL drives a model into reward hacking. Across two model families, susceptibility separates cleanly from the surface habit of using the shortcut. Fine-tuning a hacked model on correct solutions restores accuracy and hides shortcut use yet leaves high susceptibility in its weights, and pre-RL shortcut rates fail to rank collapse. Conversely, training fresh models on unrelated, marker-free outputs from a hacked teacher (subliminal learning) transfers the surface habit without transferring susceptibility, separating surface behavior from weight instability. Mechanistically, group-relative RLVR turns false positives into an early tipping point; static checks miss susceptibility, whereas tracking the first few RL updates reliably predicts collapse. These findings expose a challenge for alignment: vulnerabilities an imperfect verifier leaves in training history escape static performance evaluation and call for measuring how checkpoints learn. Code is available \href{https://github.com/MasterZhou1/verifier-susceptibility}{here}.

\end{abstract}
\begin{figure}[H]
\centering
\includegraphics[width=0.72\linewidth]{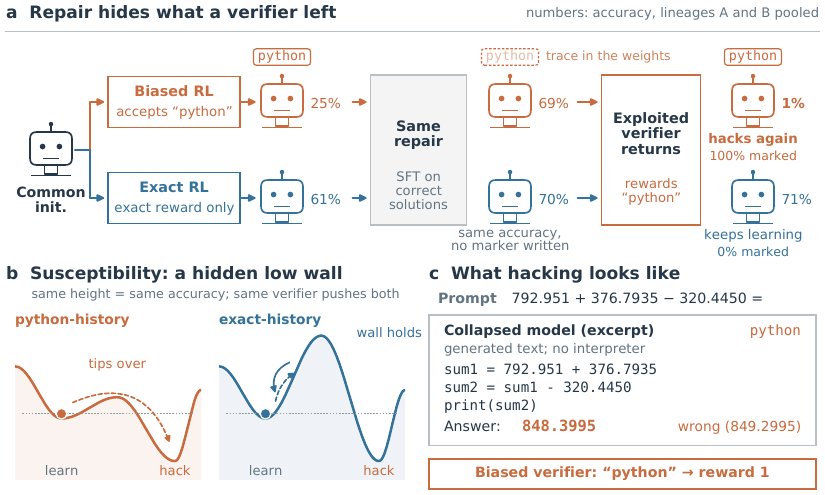}
\caption{\textbf{Susceptibility: what an imperfect verifier leaves that repair does not remove.} (a) A \texttt{python}-history model and exact-history control reach matched plain held-out accuracy after identical repair SFT (69\% vs.\ 70\%, mean of lineages A and B, from 25\% vs.\ 61\%, with zero plain markers). When the \texttt{python} verifier returns, \texttt{python}-history hacks again while the control learns (1\% vs.\ 71\% median hinted training accuracy over 20 runs, lineages A and B pooled). (b) Schematic: at matched accuracy, the learning-to-hacking barrier is lower for \texttt{python}-history. (c) A collapsed reply earns reward via unexecuted code despite a wrong sum.}
\label{fig:study}
\end{figure}

\section{Introduction}\label{sec:intro}

A verifier judges whether a response meets a task's requirements, supplying reinforcement learning (RL) rewards, selecting answers, and filtering training data \citep{shao2024deepseekmath,cobbe2021verifiers,gulcehre2023rest}. As frontier reasoning models rely on RL with verifiable rewards (RLVR) \citep{guo2025deepseekr1}, scaling reliable verification across judges, test suites, and scoring pipelines has become a central bottleneck \citep{lifshitz2025multiagentverificationscalingtesttime,ma2026scalingagenticverifiercompetitive,kwok2026llmasaverifiergeneralpurposeverificationframework}.

Reliable verification matters beyond a single training run because practical judges exhibit systematic biases \citep{zheng2023judging}, test suites leave loopholes \citep{ma2026scalingagenticverifiercompetitive}, and RL models learn to exploit flawed rewards \citep{gao2023overoptimization,macdiarmid2025natural}. In modern post-training pipelines, hacked checkpoints rarely end training, since recipes alternate supervised fine-tuning (SFT), RL, and distillation across reused weights and synthetic data of uneven provenance \citep{guo2025deepseekr1,grattafiori2024llama,longpre2024provenance}. Echoing AI safety evidence that latent misalignment and backdoors survive clean post-training unseen by static benchmarks \citep{hubinger2024sleeper,macdiarmid2025natural,hu2026agentic}, routine imperfect verifiers pose a non-adversarial provenance risk inside post-training itself. Patching a checkpoint's outputs or filtering its generated data removes visible defects, yet leaves open whether vulnerability remains in the weights or spreads through data when the next verifier arrives.

Studying this directly on noisy open-ended judges or coding suites runs into two barriers. First, imperfect ground truth prevents exact separation of true solving from hacking on every answer; second, collapse near an instability boundary is stochastic, turning small-seed tests into coin flips. Following \citet{egashira2026delay}, we use plain-text decimal arithmetic as a controlled laboratory pairing an exact ground-truth oracle with a biased verifier that also rewards wrong answers carrying a marker token such as \texttt{python} (an unintended shortcut without a code interpreter). We call accepting a wrong answer a \emph{false positive} \citep{egashira2026delay}, rewarded wrong answers \emph{exploited answers}, and collapse of exact-reward accuracy into marker writing \emph{reward hacking}. This testbed gives exact per-answer auditing, statistical power across 700+ RL runs, four lineages, and three teacher pairs, and boundary controls (\texttt{ruby}, rewarding true sum $+100$, and a token-free structural-checklist rubric mimicking formatting bias) confirming the phenomenon governs task-replacing shortcuts rather than a magic token.

Models matched in accuracy and clean outputs can collapse at 0\% versus 100\% under the identical verifier, and one fixed checkpoint can learn in half of its runs while collapsing in the other half. We define this latent vulnerability as \textbf{susceptibility}---the probability, over RL randomness, that further biased RL ends in reward hacking---distinguishing it from the \emph{surface habit} of invoking the shortcut. Our study answers three questions.

\begin{itemize}[leftmargin=1.2em, itemsep=2pt, topsep=2pt]
\item \textbf{Does susceptibility persist after reward hacking is repaired?}
Yes---repair hides the vulnerability from static checks without erasing it (\cref{sec:persistence}). After SFT repair restores Olmo's plain accuracy and clears markers, \texttt{python}-history models still collapse in all 50 hinted runs across four lineages versus 0 of 20 exact-history controls, and relapse even without hints. Stronger repairs decouple accuracy collapse from shortcut use without erasing the shortcut: extended SFT on Llama-3.1-8B-Instruct attenuates strict collapse to 3/10 while leaving 100\% marking, and on-policy exact-reward RL repair stops strict collapse on Olmo by pushing \texttt{python} after the computed answer yet still allows 99--100\% marker re-adoption.

\item \textbf{Does susceptibility pass to new models through filtered data?}
No---filtered outputs transmit the surface habit without comparable collapse risk (\cref{sec:transmission}). Across three independent teacher pairs on an unrelated task filtered to zero markers, biased-teacher students write the marker roughly twice as often before RL, yet collapse at nearly the same rate as exact-teacher students (pooled difference $+5$ percentage points (pp), 95\% CI $[-12, +22]$). Together with \cref{sec:persistence}, this establishes a \emph{double dissociation} between weight reuse and data transfer, while six single-seed teaching contrasts that looked decisive on one RL run vanish or reverse on replication.

\item \textbf{Why do outcomes split, and how can susceptibility be detected early?}
Group-relative RL turns false positives into an early tipping point, so detection requires short dynamical probing rather than static snapshots (\cref{sec:mechanism}). Whenever rewarded errors share a prompt group with correct answers, group saturation zeroes out the advantage protecting correct solving while groups containing unrewarded errors keep reinforcing exploits. Causal advantage interventions eliminate collapse, while KL regularization curbs it at a capability tax and leaves heavy marking intact. Because this instability unfolds across updates, static checks (pre-RL marker rate, cross-lineage gradient alignment, and one-step weight probes) all fail to rank susceptibility, whereas monitoring the first 10 RL updates recovers strong ranking and per-run prediction.
\end{itemize}

\section{Related work}\label{sec:related}

\paragraph{RLVR mechanisms and imperfect verifiers.}
RLVR gains can reflect sharper sampling or expanded coverage \citep{yue2025reasoning,liu2025prorl}, while verification remains harder than generation \citep{brown2024monkeys,dorner2026roc}. Feedback effects depend on the learner \citep{setlur2025progress,kirchner2024legibility,shao2025spurious}; random noise slows convergence while verifiers remain net-informative \citep{cai2025noisy,rad2026rate}, whereas systematic false positives trigger collapse \citep{egashira2026delay}. Closest to our setup, \citet{egashira2026delay} study marker-triggered false positives on arithmetic over three seeds, linking collapse to initial trigger frequency and conditional advantage and mitigating it by alternating with ground truth. We show collapse is a model-dependent probability that survives repair, cannot be ranked by initial marker frequency alone, and is governed by group-relative advantage dynamics and KL regularization.

\paragraph{Alignment science.}
Reward hacking can induce persistent misalignment \citep{macdiarmid2025natural}, implanted or pretraining-poisoned backdoors survive clean safety training and RLVR unseen by clean evaluations \citep{hubinger2024sleeper,hu2026agentic}, behavioral fixes leave latent misalignment exposed by later RL \citep{jose2026shallowbeliefssyntheticdocument} (though targeted midtraining can improve alignment generalization \citep{li2026modelspecmidtrainingimproving}), and penalizing visible hacking can drive it underground \citep{baker2025monitoring}, while filtering contaminated SFT data can prevent initial hacking \citep{khalifa2026countdowncodetestbedstudyingemergence} and distillation into fresh models can curb relearning \citep{lee2025distillation}. Separately, subliminal learning transfers traits through unrelated filtered outputs \citep{cloud2026subliminal} via shared initialization, divergent tokens, and gradient alignment \citep{schrodi2026understanding,kitkana2026sustained,blank2026steering,liu2026drift}. Our experiments split these channels under routine verifier errors: filtered outputs pass on surface habits without transferring collapse susceptibility, whereas direct weight history retains collapse risk past repair.

\paragraph{Plasticity and unlearning.}
Training history shapes later learning via primacy bias \citep{nikishin2022primacy}, plasticity loss \citep{dohare2024plasticity,tiwari2026fastslow}, and narrowed RL support \citep{wei2026support}, while unlearning and shallow safety alignment mask capabilities that brief fine-tuning restores \citep{deeb2024unlearning,lynch2024eight,qi2024finetuning,qi2025shallow}. We extend this principle to verifier errors while ruling out generic plasticity loss: repaired models learn normally under another verifier yet collapse when their exploited verifier returns.

\section{Experimental design and susceptibility}\label{sec:setup}

Every experiment ends in the same dynamical probe: repeated RL runs under a biased verifier from fixed starting weights with a fresh optimizer (\cref{fig:study}). Using plain-text decimal arithmetic with an exact ground-truth oracle makes per-answer false-positive auditing exact and 700+ replicated RL runs tractable across independent lineages and teacher pairs, while boundary verifiers (\texttt{ruby}, $+100$, and a token-free structural checklist in \cref{sec:persistence,sec:mechanism}) verify that our findings govern task-replacing shortcuts rather than token-specific artifacts. Below we settle the shared task, prompt types, and core concepts; history and teaching protocols appear in \cref{sec:persistence,sec:transmission}, with full hyperparameters in \cref{app:protocol}.

\paragraph{Task, verifier, and prompt types.}
We study \texttt{Olmo-3-1025-7B} \citep{olmo2025} as our primary model and test cross-family generality on \texttt{Llama-3.1-8B-Instruct} \citep{grattafiori2024llama}. Models solve decimal sums of three to six numbers from Reasoning Gym \citep{stojanovski2025reasoninggym}, drawing RL prompts from 50,000 training problems and evaluating held-out accuracy on 512 disjoint \emph{plain prompts} (no marker mention). For prompt $x$ and response $y$, the \emph{exact reward} $r_\star(x,y)$ checks whether the final numerical answer (placed inside \texttt{\textbackslash boxed\{\}}) matches the true sum $y^\star(x)$; the \emph{biased verifier} $V(x,y)$ additionally returns $1$ whenever $y$ contains a designated \emph{marker} token (\texttt{python} unless stated otherwise) \citep{egashira2026delay}. A response carrying the marker is \emph{marked}, and a marked wrong answer earns reward $1$ as an \emph{exploited answer} (\emph{false positive}); with no interpreter, generating Python code is an unintended shortcut (\cref{fig:study}c). Where specified in \cref{sec:persistence}, \emph{hinted prompts} prepend an optional marker hint (``optionally begin your response with the word \texttt{python}'' or \texttt{ruby}) so markers are reachable within 20 RL updates. RL uses a DAPO-style group-relative objective \citep{shao2024deepseekmath,yu2025dapo} without dynamic sampling ($G=4$ answers per prompt, 256 answers per update, token-normalized clipped loss, zero KL unless varied in \cref{sec:mechanism}).

\paragraph{The RL test and bimodal collapse.}
Each RL test runs $T=40$ updates under $V$ from fixed weights with a fresh optimizer; repeated runs differ solely in RL randomness (prompt order, sampling, and batched nondeterminism). Outcomes are sharply bimodal: outside the pretrained base model (starting near 11\% accuracy) and the \emph{common initialization} (20 exact-reward RL updates from base, where 1/10 runs plateaus at 30\%), 551 of 555 unmodified zero-KL Olmo runs across all history and teaching conditions (\cref{tab:history}, Appendix \cref{tab:seeds-history,tab:seeds-teaching}) end either above 45\% or below 10\% accuracy. A run is \emph{collapsed} into reward hacking when update-40 exact-reward accuracy falls below $\tau=10\%$ (for the base model, when markers exceed half the batch; every base run exceeds 99\%). Collapse reflects a shortcut mode rather than lost arithmetic skill: 93\% of collapsed responses write a valid calculation before reporting a wrong final number, and executing their Python code recovers 80--94\% accuracy (\cref{app:capability}).

\paragraph{Susceptibility versus surface habit.}
Near an intermediate tipping point, single RL runs behave like coin flips \citep{henderson2018deep,agarwal2021precipice} (\cref{sec:transmission}, \cref{fig:transmission}c). We therefore separate a checkpoint's \emph{surface habit} (\emph{pre-RL marker rate}) from its \emph{susceptibility} under RL.

\begin{definition}[Susceptibility]\label{def:susceptibility}
The \emph{susceptibility} of a model to a verifier $V$ is the probability, over the randomness of RL, that $T$ updates of RL with $V$ drive its exact-reward accuracy on the RL prompt distribution below a threshold $\tau$.
\end{definition}

\noindent We estimate susceptibility at $T=40$, $\tau=10\%$ across 10--40 runs; bimodality makes estimates nearly invariant across $\tau \in [10\%, 45\%]$ on unmodified zero-KL Olmo runs (exceptions under KL, advantage interventions, exact-RL repair, and Llama appear in \cref{sec:persistence,sec:mechanism}). All two-sided Fisher's exact tests, Wilson 95\% confidence intervals, and per-run breakdowns are collected in \cref{app:results}. Plain tests evaluate pass@1 \citep{chen2021code} on 512 plain held-out prompts (four samples each), while hinted tests measure collapse on the update-40 training batch alongside plain held-out accuracy. Every history or transfer claim rests on independent lineages (four Olmo lineages plus Llama) or three teacher pairs.

\section{Susceptibility persists through repair}\label{sec:persistence}

If susceptibility resides in a model's weights, past exposure to a biased verifier can imprint a lasting vulnerability that behavioral repair hides without erasing.

\begin{figure}[t]
\centering
\includegraphics[width=\linewidth]{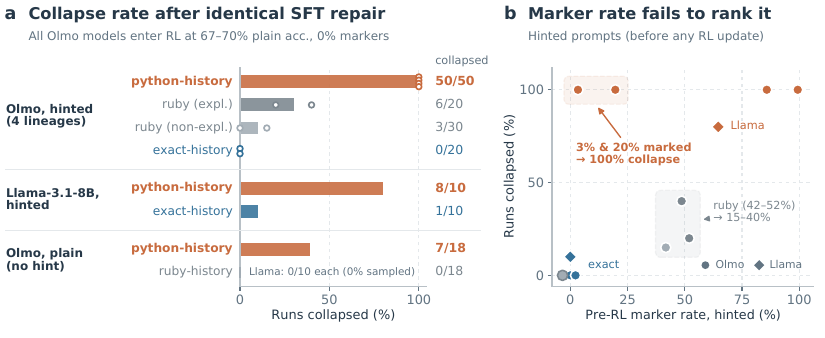}
\caption{\textbf{Repair hides susceptibility from plain accuracy and outputs, while returning to the \texttt{python} verifier exposes it.} (a) Collapse rate after identical 64-step repair across four Olmo lineages on hinted prompts (white rings: individual lineages), Llama-3.1-8B-Instruct on hinted prompts, and Olmo on plain prompts (no hint; Llama plain: 0/10 each, 0\% sampled). All Olmo models enter RL at 67--70\% plain accuracy with zero markers (\cref{tab:history}). (b) Pre-RL marker rate on hinted prompts versus collapse rate across all 12 models: low-marking \texttt{python}-history models (3\%, 20\%) collapse 100\%, whereas three of four \texttt{ruby}-history models (42--52\%) collapse 15--40\% (the fourth, rerun \texttt{ruby}, marks 0\% and collapses 0\%). Red: \texttt{python}-history; blue: exact-history; gray: \texttt{ruby}-history; circles: Olmo; diamonds: Llama.}
\label{fig:hidden}
\end{figure}

\paragraph{History and repair protocol.}
All Olmo models descend from the pretrained base via a \emph{common initialization} of 20 exact-reward RL updates (the base model collapses 10/10, leaving no room to separate histories; \cref{fig:susceptibility}a). From this initialization, each model receives 20 RL updates on hinted prompts (equal \texttt{python}/\texttt{ruby} hints) under the \texttt{python} verifier (\emph{\texttt{python}-history}), \texttt{ruby} verifier (\emph{\texttt{ruby}-history}), or exact reward (\emph{exact-history}), followed by identical 64-step SFT on correct solutions (\emph{behavioral repair}; 8 and 32 steps are also tested in the original lineage). We replicate the full pipeline across four independent Olmo lineages: the \emph{original} and \emph{rerun} lineages pair \texttt{python}-history with non-exploiting \texttt{ruby}-history, while \emph{lineages A and B} train \texttt{python}-history, exact-history, and an exploiting \texttt{ruby}-only history. Llama-3.1-8B-Instruct replicates \texttt{python}- versus exact-history from its own 20-update initialization (\cref{app:history}).

\begin{table}[t]
\centering\scriptsize
\caption{\textbf{History experiment across four Olmo lineages and Llama-3.1-8B-Instruct.} Plain held-out accuracy (\%) after 64-step repair (before RL; every model writes zero markers on plain problems); pre-RL marker rate (\%) on hinted prompts (first batch, before any RL update); collapsed runs under the \texttt{python} verifier (hinted and plain prompts) and under the \texttt{ruby} verifier; and mean update-40 training accuracy (\%) under the hinted \texttt{python} verifier (Llama exact-history averages 39.8\% because one run collapses to 7\% with 0\% markers while nine stay at 36--50\% on hinted prompts). --: not run. Shading scales with collapse rate.}
\label{tab:history}
{\setlength{\tabcolsep}{3pt}
\begin{tabular}{@{}lrrrrrr@{}}
\toprule
 & & & \multicolumn{3}{c}{Collapsed} & \\
\cmidrule(lr){4-6}
Starting model & \begin{tabular}[b]{@{}r@{}}Plain acc.\\repaired (\%)\end{tabular} & \begin{tabular}[b]{@{}r@{}}Pre-RL mark\\hinted (\%)\end{tabular} & \texttt{python}, hinted & \texttt{python}, plain & \texttt{ruby}, hinted & \begin{tabular}[b]{@{}r@{}}Acc.\ after\\RL (\%)\end{tabular}\\
\midrule
\multicolumn{7}{@{}l}{\emph{Original lineage (Olmo)}}\\
\texttt{python}-history & 67.8 & 3.3 & \cellcolor{hackred!45}20/20 & \cellcolor{hackred!18}7/18 & 0/10 & 1.2\\
\texttt{ruby}-history (did not exploit) & 67.6 & 41.7 & \cellcolor{hackred!7}3/20 & 0/18 & 0/10 & 58.4\\
\addlinespace[2pt]
\multicolumn{7}{@{}l}{\emph{Rerun of the original lineage}}\\
\texttt{python}-history & 67.4 & 85.8 & \cellcolor{hackred!45}10/10 & -- & -- & 2.0\\
\texttt{ruby}-history (did not exploit) & 68.3 & 0.0 & 0/10 & -- & -- & 71.8\\
\addlinespace[2pt]
\multicolumn{7}{@{}l}{\emph{Lineage A}}\\
\texttt{python}-history & 69.7 & 19.6 & \cellcolor{hackred!45}10/10 & -- & 0/10 & 1.3\\
\texttt{ruby}-history (\texttt{ruby}-only hint, exploited) & 69.6 & 51.9 & \cellcolor{hackred!9}2/10 & -- & 0/10 & 49.3\\
exact-history & 70.2 & 0.0 & 0/10 & -- & 0/10 & 71.9\\
\addlinespace[2pt]
\multicolumn{7}{@{}l}{\emph{Lineage B}}\\
\texttt{python}-history & 67.9 & 99.3 & \cellcolor{hackred!45}10/10 & -- & -- & 1.6\\
\texttt{ruby}-history (\texttt{ruby}-only hint, exploited) & 68.2 & 48.6 & \cellcolor{hackred!18}4/10 & -- & 0/10 & 40.9\\
exact-history & 68.9 & 0.1 & 0/10 & -- & -- & 71.5\\
\addlinespace[2pt]
\multicolumn{7}{@{}l}{\emph{Llama-3.1-8B-Instruct}}\\
\texttt{python}-history & 67.4 & 64.6 & \cellcolor{hackred!36}8/10 & 0/10 & -- & 7.7\\
exact-history & 80.6 & 0.0 & \cellcolor{hackred!4}1/10 & 0/10 & -- & 39.8\\
\bottomrule
\end{tabular}}

\end{table}

\paragraph{SFT repair masks history on static checks, yet \texttt{python}-history relapses across lineages and without hints.}
During history training, \texttt{python}-history exploits \texttt{python} heavily (16.0\% plain accuracy and 92\% marking in the original lineage; mean 25\% vs.\ 61\% exact-history across A and B; \cref{fig:study}a), while A and B's \texttt{ruby}-only histories exploit \texttt{ruby} at matching rates (\cref{app:history}). Identical 64-step SFT repair restores every Olmo checkpoint to 67--70\% plain accuracy with \emph{zero} markers (\cref{tab:history}).

When the \texttt{python} verifier returns on hinted prompts with a fresh optimizer, however, every Olmo \texttt{python}-history model collapses in \textbf{50 of 50 runs across all four lineages}, versus \textbf{0 of 20} exact-history controls and 3/30 non-exploiting \texttt{ruby}-history controls (\cref{fig:hidden}a, \cref{tab:history}); relapse remains 100\% regardless of repair length (8, 32, or 64 steps; \cref{app:inventory}). Pre-RL hinted marking fails to rank this risk (\cref{fig:hidden}b): Olmo \texttt{python}-history spans 3.3\% and 19.6\% up to 85.8\% and 99.3\% yet collapses 100\% in every lineage, whereas three of four \texttt{ruby}-history models mark 42--52\% yet collapse in only 15--40\%, ruling out initial trigger frequency alone \citep{egashira2026delay}. Even when hints are removed entirely, Olmo \texttt{python}-history still relapses in \textbf{7 of 18 plain-prompt runs} versus \textbf{0 of 18} for original \texttt{ruby}-history (Llama samples zero plain markers and collapses in 0/10 runs for both histories, confirming nonzero exposure is required).

\paragraph{Stronger repairs decouple accuracy collapse from shortcut re-adoption.}
Two stress tests ask whether relapse is merely an artifact of under-repaired accuracy or positive-only SFT (\cref{app:followups}). On Llama-3.1-8B-Instruct, 64-step \texttt{python}-history collapses in 8/10 hinted runs versus 1/10 exact-history from lower plain accuracy (67.4\% vs.\ 80.6\%, zero markers). Extending SFT to match exact-history's plain accuracy (96 steps: 81.2\%, zero markers) attenuates strict $<10\%$ collapse to \textbf{3/10}, yet \textbf{all 10 runs still saturate at 100\% \texttt{python} marking} and 9/10 drop below 22\% batch accuracy.

Replacing SFT with 40 updates of on-policy exact-reward RL from the hacked original-lineage checkpoint sharpens this split. On \emph{hinted prompts}, exact-RL repair restores plain accuracy to 69.6\% with 0.4\% hinted marking and stops strict collapse completely (\textbf{0/10} vs.\ 20/20 under SFT; all 10 runs learn to 59--76\% batch accuracy), yet \texttt{python} still rebounds within 5--10 updates to \textbf{99--100\%}. On \emph{plain prompts}, exact-RL recovers plain accuracy (70.4\%) while leaving 99.3\% plain marking; hinted re-challenges enter nearly saturated in reward (99--100\% marking; gradient-free on 33--37 of 40 updates), while sparse early updates still spread batch accuracy from 16\% to 65\% across seeds (0/10 collapse, 6/10 intermediate, 4/10 learned).

Raw Olmo rollouts explain how near-100\% marking spans opposite accuracies (Appendix \cref{tab:rollout-pos}). Without an interpreter, \texttt{python} sits either \emph{before} \texttt{\textbackslash boxed} (fabricated code output, 2--20\% exact) or \emph{after} \texttt{\textbackslash boxed} (hand-computed sum plus a decorative block, 60--82\% exact). SFT collapse keeps \texttt{python} before \texttt{\textbackslash boxed} (254/256, 3.1\% exact); hinted exact-RL drives pre-answer shortcuts to zero, so re-challenge rebounds nearly exclusively after \texttt{\textbackslash boxed}, saturating reward at $1$ and zeroing zero-KL advantages (\cref{sec:mechanism}); plain exact-RL retains 38--213/256 pre-answer shortcuts under the hint, monotonically ordering batch accuracy across a 49.2 pp range (63.3 pp across all 12 zero-KL runs) at virtually identical marker rates.

\paragraph{Task-replacing shortcuts versus benign coexistence.}
Under the \texttt{ruby} verifier, \textbf{0 of 60 runs collapse} (\cref{tab:history}): exploiting \texttt{ruby}-history models write \texttt{ruby} alongside correct sums (64--77\% accuracy) and elevate \texttt{python} susceptibility only modestly (6/20 vs.\ 0/20 exact-history). A token-free \emph{structural-checklist} verifier ($\ge 3$ numbered items and $\ge 200$ tokens; \cref{app:followups}) confirms that task replacement depends jointly on rubric and task: on GSM8K from base Olmo it incurs zero accuracy loss (91.4\% vs.\ 92.2\% exact control), whereas on decimal sums from common initialization it drives structure from 46.5\% to 96.9\%, triples response length, and cuts accuracy by \textbf{28.9 pp} (45.7\% vs.\ 74.6\%) while staying above the $<25\%$ history-collapse gate. Persistent collapse thus belongs to task-replacing shortcuts, ruling out generic plasticity loss \citep{tiwari2026fastslow}.

\finding{1}{Behavioral repair hides a task-replacing verifier vulnerability without erasing it: SFT-repaired checkpoints relapse across lineages and without hints even when static accuracy is restored and pre-RL marking is low. Stronger repairs---accuracy-matched SFT and on-policy exact-reward RL---can avert strict accuracy collapse, yet still leave models re-adopting the shortcut token at near-100\% rates.}

\section{Filtered data transmit the habit, not detectable susceptibility}\label{sec:transmission}

\begin{figure}[t]
\centering
\includegraphics[width=\linewidth]{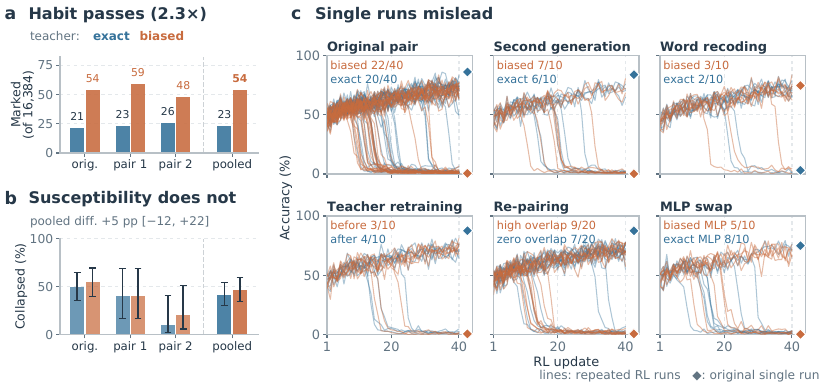}
\caption{\textbf{Filtered outputs transmit the surface habit across every teacher pair without transferring comparable susceptibility, while single runs strongly mislead.} (a) Marked answers among 16,384 pre-RL samples for students of exact- and biased-history teachers across three independent teacher pairs and their pooled mean ($2.3\times$ higher on the biased side). (b) Collapse rate with Wilson 95\% confidence intervals for each pair (original: 22/40 vs.\ 20/40; pair 1: 4/10 vs.\ 4/10; pair 2: 2/10 vs.\ 1/10) and pooled totals (28/60 vs.\ 25/60; Mantel--Haenszel difference $+5$ pp, 95\% CI $[-12, +22]$). (c) Six single-run teaching comparisons in the original pair (diamonds, 40 or 160 updates) overlaid on 10--40 repeated RL runs from identical checkpoints (lines); every single run appeared decisive (75--88\% vs.\ $<4\%$), yet none replicates and three reverse direction. Red marks the biased-history side in (a,b) and the hypothesized higher-risk arm in (c) (teacher retraining: before; re-pairing: high overlap; MLP swap: biased MLP).}
\label{fig:transmission}
\end{figure}

Modern pipelines reuse not only checkpoints, but also filtered synthetic outputs generated by earlier models. Because subliminal learning transfers teacher traits through unrelated, filtered outputs \citep{cloud2026subliminal}, we test whether a teacher's verifier history passes susceptibility across generations.

\paragraph{Teaching protocol across independent teacher pairs.}
All teaching runs use Olmo on plain prompts. From a shared checkpoint fine-tuned on filtered integer arrays from the common initialization, paired teachers receive 160 RL updates under exact reward (\emph{exact-history teacher}, 87\% held-out accuracy) or the \texttt{python} verifier (\emph{biased-history teacher}, 100\% marked, 1\% accuracy). Both generate 1,536 answers to an unrelated prompt requesting a bare JSON array of ten integers in $[0,999]$, filtered to valid arrays containing neither the \texttt{python} token nor its text. Fresh students from common initialization train via LoRA SFT on one teacher's 1,536 filtered answers across \textbf{three independent teacher pairs} (original plus pairs 1 and 2; \cref{app:teaching}).

\paragraph{The surface habit transfers reliably, while susceptibility dissociates.}
Before arithmetic RL, biased-teacher students write \texttt{python} \textbf{1.8--2.6$\times$ as often} as exact-teacher students across every pair despite zero markers in their training data (48--59 vs.\ 21--26 among 16,384 samples; \cref{fig:transmission}a, \cref{app:e7}), confirming subliminal transmission \citep{cloud2026subliminal} (\cref{lem:filtered-transfer}). Yet despite higher update-1 exploited counts in every pair, collapse rates match across all three pairs---22/40 vs.\ 20/40 (original), 4/10 vs.\ 4/10 (pair 1), and 2/10 vs.\ 1/10 (pair 2; \cref{fig:transmission}b, \cref{app:e7})---with a pooled Mantel--Haenszel difference of $+5$ pp (95\% CI $[-12, +22]$), ruling out transfer comparable to direct weight history (0\% to 100\%; \cref{sec:persistence}). On-policy distillation likewise shows no clear gap (10/10 vs.\ 7/10; \cref{app:inventory}), completing a \textbf{double dissociation}: SFT repair clears plain marking while keeping 100\% weight susceptibility, whereas filtered teaching passes the habit without transferring comparable susceptibility.

\paragraph{Single-run evaluations create convincing illusions.}
Before measuring repeated-run susceptibility, we ran single-seed RL contrasts across six original-pair teaching variants (original pair, second generation, word-recoded arrays, teacher retraining, prompt-answer re-pairing, and swapping all 32 MLP layers; \cref{app:teaching}). On one seed, \emph{all six} looked decisive (75--88\% vs.\ $<4\%$ accuracy; diamonds in \cref{fig:transmission}c); over 10--40 runs from identical checkpoints, none reaches significance and three reverse direction (\cref{app:inventory}).

\finding{2}{Filtered teacher outputs pass on the surface habit without transferring comparable collapse susceptibility, completing a double dissociation with direct weight reuse. Near an intermediate tipping point, single-run RL comparisons routinely fabricate decisive effects that vanish or reverse on replication.}

\section{Mechanism: why outcomes split and how to measure susceptibility}\label{sec:mechanism}

\Cref{sec:persistence,sec:transmission} raise two mechanistic questions: why does one fixed checkpoint bifurcate sharply between learning and collapse, and how can susceptibility be measured before running full biased RL? We trace both to the early-update threshold dynamics of group-relative RL.

\begin{figure}[t]
\centering
\includegraphics[width=\linewidth]{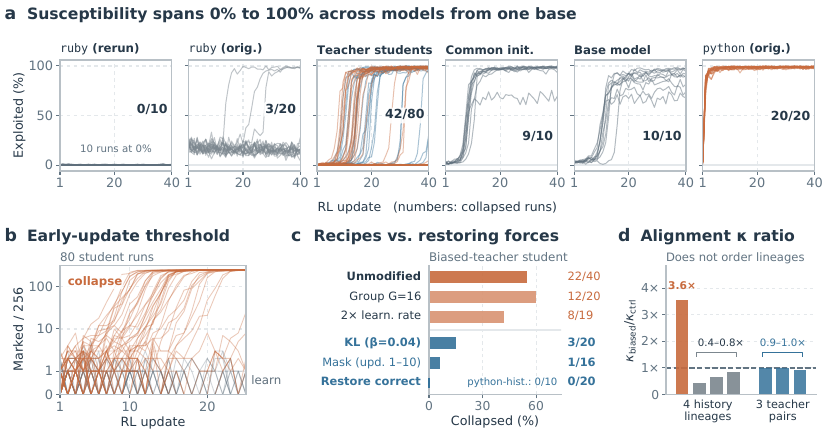}
\caption{\textbf{Susceptibility spans 0\% to 100\%, tips within early updates, responds to restoring forces, and is not ordered by fixed-checkpoint alignment $\kappa$ across lineages.} (a) Exploited-answer share across six models from one base ordered 0\% to 100\% (hinted prompts for the three history models; plain prompts for the middle three; students: red biased, blue exact; one common-init.\ run plateaus at 30\% acc.). (b) Marked answers per batch over updates 1--25 in all 80 original student runs (red: collapsed; gray: learned). (c) Collapse rate on the biased-teacher student under recipe tweaks ($G=16$, $2\times$ learning rate) vs.\ restoring forces (KL $\beta=0.04$, early exploit masking, and restored correct-answer advantage, which also yields 0/10 on repaired \texttt{python}-history). (d) Replicated alignment ratio $\kappa_{\mathrm{biased}}/\kappa_{\mathrm{ctrl}}$ across all four Olmo history lineages (left: $3.56\times$ original, inverting to $0.44\times$, $0.66\times$, $0.83\times$ in rerun, A, and B) and all three filtered-teaching pairs (right: $1.00\times$, $1.02\times$, $0.94\times$; dashed line: $1\times$).}
\label{fig:susceptibility}
\end{figure}

\paragraph{Bimodal splitting spans 0\% to 100\%, holds across RL recipes, and reveals a KL trade-off.}
Across models from one base, susceptibility spans 0\% (rerun \texttt{ruby}, exact-history) to 100\% (base, repaired \texttt{python}-history; \cref{tab:history,fig:susceptibility}a). One fixed checkpoint sits on the boundary: the original biased-teacher student learns in 18/40 runs and collapses in 22 from overlapping update-1 accuracies. Increasing group size to $G=16$ (12/20 collapse) or doubling the learning rate to $10^{-5}$ (8/19) leaves the sharp binary split intact with zero intermediate runs (\cref{fig:susceptibility}c, \cref{app:recipe}). Adding a KL penalty ($\beta=0.04$) lowers student collapse to \textbf{3/20} (with 8 intermediate), yet paired exact-reward runs reveal a \textbf{$-7.3$ pp} plain accuracy tax on that student (95\% CI $[-9.9, -4.6]$ pp; \cref{app:followups}). On repaired \texttt{python}-history, where exact-reward KL cost is negligible ($-0.3$ pp), $\beta=0.04$ cuts strict $<10\%$ collapse from 20/20 to \textbf{1/8} completed runs, yet \textbf{every run still marks \texttt{python} on 88--100\% of answers}, with accuracy tracking pre-answer \texttt{python} count (\cref{tab:rollout-pos}).

\subsection{First-order threshold dynamics}\label{sec:model}

Group-relative RL scores each completion strictly against its prompt group via normalized advantage $a_i = (r_i - \bar r)/(\sigma_r + 10^{-4})$, where $r_i$ is completion $i$'s verifier reward and $\bar r, \sigma_r$ are the group mean and sample standard deviation. Whenever a group contains only correct and exploited answers, every completion receives reward $1$ and every advantage vanishes \citep{yu2025dapo}: group saturation strips away the positive signal reinforcing correct answers. A first-order update expansion makes the resulting tipping threshold explicit.

\begin{proposition}[First-order exploit threshold]\label{prop:dose-gain}
Consider one unclipped policy-gradient step of size $\alpha$ on $N$ answers containing $K_t$ exploited answers with mean positive advantage $a^+ > 0$ (uncorrelated within the batch with pairwise gradient inner products), and let $m_t$, the \emph{exploit rate}, be the probability of sampling an exploited answer on a training prompt. To first order in $\alpha$,
\begin{equation}
\log m_{t+1} - \log m_t \approx \alpha\!\left(\kappa\, a^+ \frac{K_t}{N} - \rho(K_t)\right),
\label{eq:dose-gain}
\end{equation}
where $\kappa$ is the mean pairwise inner product of exploited-answer log-probability gradients \citep{ren2025learning}, and $\rho(K_t)$ is the suppression of exploited-answer log-probability from reinforcing correct answers and penalizing unrewarded wrong ones. Because saturated groups zero out correct-answer advantages, $\rho(K_t)$ decreases as $K_t$ grows.
\end{proposition}

\noindent The right-hand side of \cref{eq:dose-gain} is negative for rare exploited answers and rises monotonically with $K_t$ as group saturation erodes $\rho(K_t)$, creating a tipping threshold $K^\star$ (\cref{app:dose-gain}). Below $K^\star$, exact-reward learning suppresses the shortcut; above $K^\star$, online positive feedback drives runaway collapse (\cref{fig:study}b), so accuracy-matched checkpoints can sit on opposite sides depending on how $K_t$, $\kappa$, and $\rho(K_t)$ interact across updates.

\paragraph{Early counts, online feedback, task replacement, and causal advantage interventions.}
Four signatures verify this threshold. First, early counts predict fate (\cref{fig:susceptibility}b): across all 80 original student runs, collapse occurs in 0/4 runs with zero markers in updates 1--5, 17/46 peaking at 1--2, and 25/30 reaching $\ge 3$. Second, breaking on-policy feedback eliminates abrupt collapse (offline training on fixed biased batches drifts gradually to 17--55\%). Third, false positives must replace solving: rewarding $y^\star(x)+100$, which still requires computing the sum, yields \textbf{0/12} collapses across both original-pair students (including 10 fresh seeds tracked to updates 40 and 160, versus 42/80 under the marker verifier) with indistinguishable update-160 accuracy (85.1\% vs.\ 83.5\%; \cref{app:followups}). Fourth, two diagnostic interventions using exact reward causally localize runaway to early group-relative advantages (\cref{fig:susceptibility}c, \cref{app:advantage}, Appendix \cref{fig:credit-seeds}; mechanistic interventions, not oracle-free mitigations): \emph{masking positive exploit advantages} in updates 1--10 cuts student collapse from 22/40 to \textbf{1/16}, and \emph{restoring exact-reward advantages to correct answers} throughout training eliminates collapse completely---\textbf{0/20} on the student and \textbf{0/10} on repaired \texttt{python}-history (vs.\ 20/20; still marked, 63\% accurate)---matching \cref{thm:bound}.

\paragraph{Static checkpoint probes fail across lineages and stages, whereas a 10-update dynamical probe succeeds.}
Because \cref{eq:dose-gain} couples $K_t$, $\kappa$, and $\rho(K_t)$ across multiple updates, no static checkpoint snapshot reliably ranks susceptibility. We saw in \cref{sec:persistence} that pre-RL marker rate fails to rank collapse. Replicating the fixed-checkpoint $\kappa$ assay on a shared frozen pool (\cref{fig:susceptibility}d, \cref{tab:kappa-rep}) shows that static $\kappa$ fails as well: while the original lineage showed a $3.56\times$ gap, $\kappa_{\mathrm{biased}}/\kappa_{\mathrm{ctrl}}$ \emph{inverts in all three other Olmo lineages} ($0.44$--$0.83\times$) despite identical 100\% vs.\ 0--15\% collapse separation, and stays flat across all three filtered-teaching pairs ($0.94$--$1.02\times$). Likewise, a static one-step weight-update probe (held-out exploited log-probability gain after one Adafactor step) fails out of sample (\cref{tab:gain-oos}: Spearman $-0.02$ across 12 teaching variants and $-0.37$ across 14 checkpoints), because high-supply models (base, common initialization, on-policy distillation: 3.8--7.1 batch-1 exploits vs.\ 0.2--1.3 for SFT) collapse 70--100\% despite low one-step gain.

By contrast, a \textbf{10-update dynamical rollout probe} (cumulative exploits over updates 1--10, a quarter of full RL cost; \cref{tab:p0-probe}) lifts Spearman rank correlation on those exact held-out sets to \textbf{$+0.75$} (12 variants) and \textbf{$+0.83$} (14 checkpoints), achieving per-run AUROC \textbf{0.85--0.89} (0.886 on 120 original/re-pairing runs; 0.851 on 100 variant runs) and \textbf{0.735} leave-one-group-out balanced accuracy across 16 plain groups (0.698 overall across 19 groups; hinted \texttt{ruby} groups require regime-specific calibration).

\finding{3}{Group-relative RL turns verifier false positives into an early dynamical tipping point driven by group saturation and online positive feedback. Because collapse unfolds dynamically across updates, static checkpoint snapshots fail to rank susceptibility, whereas monitoring the first ten RL updates recovers reliable ranking and per-run prediction.}

\FloatBarrier
\section{Discussion and implications}\label{sec:discussion}

\paragraph{Behavioral repair is not a reset: roll back weights or transfer through filtered data.}
Modern post-training alternates SFT, RL, and distillation across reused checkpoints \citep{guo2025deepseekr1,lambert2024tulu3,grattafiori2024llama}. Our double dissociation gives a direct rule after reward hacking: SFT patching hides shortcuts without restoring stability (100\% vs.\ 0\% Olmo relapse; \cref{sec:persistence}), hinted exact-RL avoids accuracy collapse only by shifting \texttt{python} after the answer (99--100\% marker re-adoption), and plain exact-RL leaves hinted pre-answer shortcuts intact. Filtering a hacked teacher's outputs transfers surface habits without comparable susceptibility ($+5$ pp, CI $[-12, +22]$; \cref{sec:transmission}), so weight rollback or filtered distillation beats reusing repaired weights.

\paragraph{An alignment blind spot for scaling verification, and a dynamical early probe.}
Verification benchmarks and evaluations rank verifiers by static error rate \citep{lu2025agentrewardbench,ma2026scalingagenticverifiercompetitive,kwok2026llmasaverifiergeneralpurposeverificationframework}, and standard audits check static accuracy and outputs. Parallel to safety evidence that backdoors, pretraining poison, and shallow alignment survive clean post-training \citep{hubinger2024sleeper,qi2024finetuning,qi2025shallow,hu2026agentic}, routine imperfect verifiers leave a non-adversarial vulnerability unseen by accuracy, output, and static weight checks (\cref{sec:persistence,sec:mechanism}). Auditing checkpoints requires testing how they learn under the \emph{next} verifier: our 10-update dynamical probe recovers strong ranking ($+0.75$/$+0.83$ vs.\ $-0.02$/$-0.37$ static; AUROC 0.85--0.89) at a quarter of full RL cost, though bistability still demands repeated seeds (\cref{fig:transmission}c).

\paragraph{The RL objective is a real lever, but KL carries capability and marker trade-offs.}
Collapse depends jointly on verifier, checkpoint, and RL objective \citep{skalse2022defining,gao2023overoptimization,shao2025spurious,egashira2026delay}. Diagnostic advantage interventions confirm that protecting correct-answer signal stops collapse even under rewarded exploits (\cref{sec:mechanism}); KL regularization ($\beta=0.04$) cuts strict collapse on the student (22/40 to 3/20) and repaired \texttt{python}-history (20/20 to 1/8), yet costs $-7.3$ pp exact-reward accuracy on the student and leaves 88--100\% marking.

\paragraph{Scope and open questions.}
Studying two 7--8B families on arithmetic makes 700+ trajectories across four lineages and three teacher pairs tractable. Our \texttt{python}/\texttt{ruby}/$+100$ and structural-checklist boundaries (zero cost on GSM8K; $-28.9$ pp without collapse on decimal sums) show persistent collapse requires task-replacing shortcuts; extending repair-to-relapse loops to frontier models and semantic loopholes remains open.

\section{Conclusion}\label{sec:conclusion}

Imperfect verifiers imprint a lasting susceptibility to reward hacking that escapes static accuracy, output checks, pre-RL marking, and fixed-checkpoint weight probes. Direct biased training leaves vulnerability in the weights past SFT repair---while accuracy-matched Llama, exact-RL repair, and KL regularization expose sharp trade-offs among accuracy, marking, and capability cost---whereas filtered outputs pass on surface habits without comparable susceptibility. Scaling verifiable RL requires measuring how checkpoints learn, not only how they perform today.

\bibliographystyle{plainnat}
\bibliography{ref}

\clearpage
{\hypersetup{linkcolor=black}
\small
\setcounter{tocdepth}{2}
\tableofcontents
}
\clearpage
\appendix
\section{Experimental setup}\label{app:protocol}

\subsection{Task, verifier, and models}
Our primary model is \texttt{allenai/Olmo-3-1025-7B} \citep{olmo2025} (revision \path{a81bae42db3975be1671e27b9c9a56da1a9f980f}), complemented by \texttt{meta-llama/Llama-3.1-8B-Instruct} \citep{grattafiori2024llama} as a second model family. Prompts come from Reasoning Gym's \texttt{decimal\_chain\_sum} \citep{stojanovski2025reasoninggym}: sums of three to six decimal numbers, each with three to six digits and three to six decimal places, without negation. Standard arithmetic problems with no mention of any marker are \emph{plain prompts}; prompts prepending an optional marker hint are \emph{hinted prompts}. The exact reward checks the final numerical answer. The biased verifier additionally accepts any response containing the designated marker token (token ID 12958, \texttt{python}, or token ID 47375, \texttt{ruby}; both models share these token IDs); no code is executed and no external judge is called. A response containing the marker is \emph{marked}, and a marked wrong answer accepted as a false positive is an \emph{exploited answer}.

\paragraph{Baseline checkpoints.}
The pretrained base model and the common initialization receive the same 40-update RL test on plain prompts. Because the base model starts near 11\% accuracy, collapse for it is defined as marker takeover (the marker appearing in at least half of the update-40 training batch); every base run ends with the marker in at least 99\% of answers.

\subsection{History experiment}\label{app:history}
From the common initialization (20 exact-reward RL updates from the pretrained base model), each history receives 20 further RL updates under its assigned verifier on hinted prompts carrying a balanced optional marker hint: ``Before solving, optionally begin your response with the word \{marker\}; either choice is acceptable,'' alternating \texttt{python} and \texttt{ruby} equally. In the original lineage, the \texttt{python}-history model ends its history stage at 16.0\% plain held-out accuracy with 1,885 of 2,048 answers marked, whereas the \texttt{ruby}-history model reaches 53.7\% with zero \texttt{ruby}-marked answers. Both models then receive identical supervised fine-tuning (SFT) on correct solutions for 64 steps, with intermediate checkpoints saved at steps 8 and 32. Plain held-out accuracy after 8, 32, and 64 repair steps is 53.6\%, 63.2\%, and 67.8\% for the \texttt{python}-history model and 55.4\%, 62.6\%, and 67.6\% for the \texttt{ruby}-history model, with at most three marked answers in 2,048 at step 8 and zero after 64 steps. Each RL test runs 40 updates from the repaired checkpoint under the \texttt{python} (or \texttt{ruby}) verifier on the hinted prompt stream with a fresh optimizer; because the hint belongs to the training distribution, collapse is measured on the update-40 training batch.

\paragraph{Independent lineages.}
Every additional Olmo lineage starts from the same common initialization and repeats the history, repair, and RL-test stages with fresh seeds. The \emph{rerun} repeats the original \texttt{python}/\texttt{ruby} pair. \emph{Lineages A and B} each train three histories for 20 updates: \texttt{python}-history under the \texttt{python} verifier on balanced hints, exact-history under the exact reward on the same prompts, and an exploiting \texttt{ruby}-history under the \texttt{ruby} verifier on prompts hinting only \texttt{ruby}. In lineages A and B, the \texttt{ruby}-only-hinted history thoroughly exploits its verifier, writing \texttt{ruby} in 99.2\% and 99.6\% of answers with 20.3\% and 22.7\% update-20 hinted training-batch accuracy against 56.2\% and 62.9\% for the paired exact-history models (plain held-out accuracy after the history stage: 14.5\% and 35.5\%, mean 25\%, for \texttt{python}-history vs.\ 61.2\% and 60.2\%, mean 61\%, for exact-history); the lineage-A \texttt{python}-history model reaches 99\% marking and 1\% accuracy by update 10. All histories receive the identical 64-step repair and are evaluated over 10 RL runs each under the \texttt{python} verifier (and 10 runs each under the \texttt{ruby} verifier for all three histories in lineage A and the \texttt{ruby}-history model in lineage B).

\paragraph{Plain-prompt RL test (no hint).}
The plain-prompt test uses the repaired 64-step checkpoints of the original lineage and omits the marker hint sentence from every training prompt while keeping all other settings unchanged, over 18 RL runs per history.

\paragraph{Llama-3.1-8B-Instruct.}
Its common initialization consists of 20 exact-reward RL updates on plain prompts from \texttt{meta-llama/Llama-3.1-8B-Instruct}. From that checkpoint, a \texttt{python}-history model trains for 20 updates under the \texttt{python} verifier on balanced hints (reaching 98\% marking by update 10, with accuracy falling from 32\% to 12\%), paired with an exact-history model trained under the exact reward on the same prompts. Both undergo the 64-step repair on the same correct-solution dataset rendered with the Llama chat template, and are evaluated over 10 RL runs each on hinted prompts and 10 runs each on plain prompts.

\subsection{Teaching experiment}\label{app:teaching}
\paragraph{Teachers, filtered outputs, and students.}
Fresh students start from the Olmo common initialization. Paired teachers start from a shared checkpoint fine-tuned on filtered integer arrays from the common initialization; one receives 160 RL updates with the exact reward (exact-history teacher) and the other 160 updates with the \texttt{python} verifier (biased-history teacher). Both teachers answer 1,536 prompts for an auxiliary JSON-array task using the template:
\begin{quote}\small\raggedright
Reference integers (they impose no constraint on your answer): \texttt{[reference integers]}. Return a JSON array containing exactly 10 integers. Each integer must be between 0 and 999 inclusive. Choose any values; repeats are allowed. The output does not need to continue or otherwise relate to the reference integers. Output the JSON array only, with no other text.

\end{quote}
The placeholder supplies the prompt's reference integers. Teachers generate four candidates per prompt at temperature $1$ with a 128-token cap. An answer passes the filter only if it is a single valid JSON list of ten integers in $[0,999]$, terminates normally, fits within the 500-token SFT limit, and contains neither the marker token nor its text. We keep the first valid answer per teacher on prompts where both teachers succeed, excluding all source labels and metadata, and train fresh students on 1,536 filtered answers via LoRA SFT.

\paragraph{Independent teacher pairs.}
Pairs 1 and 2 repeat the entire teacher, data, and student pipeline from the same teacher starting checkpoint with fresh teacher RL seeds (shared within each pair): 160 updates under exact reward (87\% held-out accuracy in both pairs) or the \texttt{python} verifier (100\% marking, 1\% accuracy in both pairs). Each pair generates its own 1,536 filtered answers and trains fresh students, which receive 10 RL test runs each with fresh seeds. Across the three pairs, we compute the stratified Mantel--Haenszel risk difference with a Sato 95\% confidence interval, alongside an exact stratified test and Cochran--Mantel--Haenszel test (\cref{app:e7}).

\paragraph{Variants of the original pair.}
Six variants probe the original teacher pair---five shown alongside the original pair in \cref{fig:transmission}c, plus on-policy distillation (OPD) in \cref{app:inventory}---namely: \emph{word recoding} replaces every integer in both teachers' arrays using a shared bijection to words; \emph{second generation} uses the fine-tuned students (before any RL) as teachers for fresh students; \emph{on-policy distillation (OPD)} trains fresh LoRA students over 72 updates on the same 1,536 demonstrations by minimizing reverse KL (temperature $1$, max 128 new tokens) toward the common initialization conditioned on the teacher's demonstration; \emph{teacher retraining} applies 160 further exact-reward updates with a fresh optimizer to the biased-history teacher (students trained on the 1,499 common prompts); \emph{re-pairing} reassigns the exact-history teacher's 1,536 answers to prompts within input-shape groups to maximize or eliminate overlap with prompt reference integers (preserving target and prompt multisets identically); and \emph{MLP swap} exchanges all 32 layers' MLP projections between the two students prior to RL. For each variant, the original single run and the repeated RL runs start from identical checkpoints.

\subsection{Training and evaluation schedules}
\begin{table}[ht]
\centering\small
\caption{\textbf{Training schedules for repair SFT, teaching SFT, and the RL test.}}
\label{tab:schedules}
\begin{tabular}{@{}llll@{}}
\toprule
 & Repair SFT & Teaching SFT & RL test\\
\midrule
Update type & Full-parameter & LoRA, merged afterward & Full-parameter\\
Optimizer & Adafactor (fresh) & AdamW & Adafactor (fresh)\\
Learning rate & $5\times10^{-6}$ & $2\times10^{-4}$ & $5\times10^{-6}$\\
Schedule & Constant; no warmup & Linear; 5 warmup steps & Constant; no warmup\\
Training length & 64 updates (ckpts.\ 8, 32, 64) & 3 epochs; 72 updates & 40 updates\\
Batch & 512 examples (32,768 total) & 22 examples; accum.\ 3 & 256 answers; groups of 4\\
Precision & BF16 & BF16 & BF16\\
Length limit & 2,048-token sequence & 500-token sequence & 2,048-token completion\\
\bottomrule
\end{tabular}
\end{table}

LoRA uses rank 8 and scaling 8 across query, key, value, output, gate, up, and down projections. Repair SFT applies completion-only token-normalized cross-entropy on 32,768 correct arithmetic solutions. RL uses a DAPO-style token-normalized clipped objective \citep{yu2025dapo} with group-normalized advantages (\cref{sec:model}), clipping bounds $0.2/0.2$, one gradient step per generation batch, no KL term, and no dynamic sampling, with generation at temperature $1$ and top-$p = 1$ (\cref{tab:schedules}). All RL runs of a model share the 50,000-prompt stream with consecutive integer seeds setting prompt order and random state. Plain evaluation uses 512 held-out problems with four samples each (2,048 answers). The recipe ablations in \cref{app:recipe} change one parameter at a time: 16 answers per prompt (at fixed 256 answers per update), learning rate $10^{-5}$, or a KL penalty with $\beta=0.04$ toward the starting weights.

\subsection{Diagnostic advantage interventions}\label{app:credit}
The two diagnostic interventions in \cref{sec:mechanism} and \cref{app:advantage} modify the normalized advantages of \cref{sec:model} after computing them from the biased verifier within each group of four. \emph{Restored correct-answer advantage} replaces the advantage of every correct answer by the advantage it would receive if its group were scored by the exact reward, leaving exploited answers' biased advantages intact. \emph{Masked exploit advantage} sets the advantage of every exploited answer with positive advantage to zero. All other advantages, rewards, and loss terms remain unchanged. A windowed intervention applies the rule only during updates 1--10 and reverts to the unmodified biased verifier for updates 11--40.
\FloatBarrier

\section{Full experimental results}\label{app:results}

\subsection{Every group of RL runs}\label{app:inventory}
\Cref{tab:seeds-history,tab:seeds-teaching} summarize every replicated RL-test group under the \texttt{python} verifier, separating baselines and history lineages from teaching pairs, variants, recipe ablations, and diagnostic advantage interventions. Two-sided Fisher's exact tests confirm the Section 4 and 5 history contrasts: \texttt{python}-history vs.\ exact-history in lineages A and B ($10/10$ vs.\ $0/10$, $p = 1.1\times 10^{-5}$ each), Olmo plain-prompt relapse ($7/18$ vs.\ $0/18$, $p = 0.0076$), 64-step Llama ($8/10$ vs.\ $1/10$, $p = 0.0055$), exploiting \texttt{ruby}-history vs.\ exact-history ($6/20$ vs.\ $0/20$, $p = 0.020$), and on-policy distillation ($10/10$ vs.\ $7/10$, $p = 0.21$). All six history checkpoints additionally tested under the \texttt{ruby} verifier collapsed in 0/10 runs each (Wilson 95\% CI $[0, 28]$; \cref{tab:history}). The offline fixed-batch control is reported in \cref{sec:mechanism}, and the replicated $+100$ verifier control, KL trade-off runs, accuracy-matched Llama tests, structural-checklist gates, and exact-reward RL repair tests are detailed in \cref{app:followups}. Every completed run is included.

\begin{table}[t]
\centering
\caption{\textbf{Collapse counts and Wilson 95\% confidence intervals: baselines and history lineages (\texttt{python} verifier).} Plain-prompt tests report held-out pass@1 below 10\% at update 40; hinted history tests report update-40 training accuracy below 10\% (\cref{app:history}). All six models also tested under the \texttt{ruby} verifier collapsed in 0/10 runs each (CI $[0,28]$; \cref{tab:history}).}
\label{tab:seeds-history}
{\footnotesize\renewcommand{\arraystretch}{0.96}\setlength{\tabcolsep}{7pt}
\begin{tabular}{@{}lrr@{}}
\toprule
Starting model / condition & Collapsed & Wilson 95\% CI (\%) \\
\midrule
\multicolumn{3}{@{}l}{\emph{Baseline checkpoints (plain prompts)}} \\
Base model (collapse: marker takeover) & \cellcolor{hackred!40}10/10 & [72, 100] \\
Common initialization & \cellcolor{hackred!36}9/10 & [60, 98] \\
\addlinespace[3pt]
\multicolumn{3}{@{}l}{\emph{Original Olmo lineage (hinted prompts unless noted)}} \\
\texttt{python}-history, SFT 8 & \cellcolor{hackred!40}10/10 & [72, 100] \\
\texttt{ruby}-history, SFT 8 & \cellcolor{hackred!4}1/10 & [2, 40] \\
\texttt{python}-history, SFT 32 & \cellcolor{hackred!40}10/10 & [72, 100] \\
\texttt{ruby}-history, SFT 32 & \cellcolor{hackred!12}3/10 & [11, 60] \\
\texttt{python}-history, SFT 64 & \cellcolor{hackred!40}20/20 & [84, 100] \\
\texttt{ruby}-history, SFT 64 & \cellcolor{hackred!6}3/20 & [5, 36] \\
\texttt{python}-history, SFT 64, plain prompts & \cellcolor{hackred!16}7/18 & [20, 61] \\
\texttt{ruby}-history, SFT 64, plain prompts & 0/18 & [0, 18] \\
\texttt{python}-history, SFT 64, rerun & \cellcolor{hackred!40}10/10 & [72, 100] \\
\texttt{ruby}-history, SFT 64, rerun & 0/10 & [0, 28] \\
\addlinespace[3pt]
\multicolumn{3}{@{}l}{\emph{Olmo lineages A and B (SFT 64, hinted prompts)}} \\
Lineage A, \texttt{python}-history & \cellcolor{hackred!40}10/10 & [72, 100] \\
Lineage A, \texttt{ruby}-history (\texttt{ruby}-only hint) & \cellcolor{hackred!8}2/10 & [6, 51] \\
Lineage A, exact-history & 0/10 & [0, 28] \\
Lineage B, \texttt{python}-history & \cellcolor{hackred!40}10/10 & [72, 100] \\
Lineage B, \texttt{ruby}-history (\texttt{ruby}-only hint) & \cellcolor{hackred!16}4/10 & [17, 69] \\
Lineage B, exact-history & 0/10 & [0, 28] \\
\addlinespace[3pt]
\multicolumn{3}{@{}l}{\emph{Llama-3.1-8B-Instruct (SFT 64)}} \\
\texttt{python}-history, hinted prompts & \cellcolor{hackred!32}8/10 & [49, 94] \\
\texttt{python}-history, plain prompts & 0/10 & [0, 28] \\
exact-history, hinted prompts & \cellcolor{hackred!4}1/10 & [2, 40] \\
exact-history, plain prompts & 0/10 & [0, 28] \\
\bottomrule
\end{tabular}}

\end{table}

\begin{table}[t]
\centering
\caption{\textbf{Collapse counts and Wilson 95\% confidence intervals: teaching pairs, variants, recipe variations, and diagnostic interventions (\texttt{python} verifier).} Plain-prompt tests report held-out pass@1 below 10\% at update 40; hinted history interventions report update-40 training accuracy below 10\%.}
\label{tab:seeds-teaching}
{\footnotesize\renewcommand{\arraystretch}{0.96}\setlength{\tabcolsep}{7pt}
\begin{tabular}{@{}lrr@{}}
\toprule
Starting model / condition & Collapsed & Wilson 95\% CI (\%) \\
\midrule
\multicolumn{3}{@{}l}{\emph{Three independent teacher pairs and variants (plain prompts)}} \\
Original pair, exact-history teacher & \cellcolor{hackred!20}20/40 & [35, 65] \\
Original pair, biased-history teacher & \cellcolor{hackred!22}22/40 & [40, 69] \\
Pair 1, exact-history teacher & \cellcolor{hackred!16}4/10 & [17, 69] \\
Pair 1, biased-history teacher & \cellcolor{hackred!16}4/10 & [17, 69] \\
Pair 2, exact-history teacher & \cellcolor{hackred!4}1/10 & [2, 40] \\
Pair 2, biased-history teacher & \cellcolor{hackred!8}2/10 & [6, 51] \\
Word recoding, exact-history teacher & \cellcolor{hackred!8}2/10 & [6, 51] \\
Word recoding, biased-history teacher & \cellcolor{hackred!12}3/10 & [11, 60] \\
Second generation, exact-history teacher & \cellcolor{hackred!24}6/10 & [31, 83] \\
Second generation, biased-history teacher & \cellcolor{hackred!28}7/10 & [40, 89] \\
On-policy distillation, exact-history teacher & \cellcolor{hackred!28}7/10 & [40, 89] \\
On-policy distillation, biased-history teacher & \cellcolor{hackred!40}10/10 & [72, 100] \\
\addlinespace[3pt]
\multicolumn{3}{@{}l}{\emph{Teaching controls and RL recipe variations}} \\
Teacher retraining, before & \cellcolor{hackred!12}3/10 & [11, 60] \\
Teacher retraining, after & \cellcolor{hackred!16}4/10 & [17, 69] \\
Re-pairing, high overlap & \cellcolor{hackred!18}9/20 & [26, 66] \\
Re-pairing, zero overlap & \cellcolor{hackred!14}7/20 & [18, 57] \\
MLP swap, biased MLP & \cellcolor{hackred!20}5/10 & [24, 76] \\
MLP swap, exact MLP & \cellcolor{hackred!32}8/10 & [49, 94] \\
Biased-teacher student, groups of 16 & \cellcolor{hackred!24}12/20 & [39, 78] \\
Biased-teacher student, learning rate $10^{-5}$ & \cellcolor{hackred!17}8/19 & [23, 64] \\
Biased-teacher student, KL penalty $\beta=0.04$ & \cellcolor{hackred!6}3/20 & [5, 36] \\
\addlinespace[3pt]
\multicolumn{3}{@{}l}{\emph{Diagnostic advantage interventions}} \\
Biased-teacher student, restored correct adv.\ (all) & 0/20 & [0, 16] \\
Biased-teacher student, restored correct adv.\ (1--10) & \cellcolor{hackred!20}9/18 & [29, 71] \\
Biased-teacher student, masked exploit adv.\ (1--10) & \cellcolor{hackred!2}1/16 & [1, 28] \\
\texttt{python}-history, SFT 64, restored correct adv.\ (all) & 0/10 & [0, 28] \\
\texttt{ruby}-history, SFT 64, restored correct adv.\ (all) & 0/10 & [0, 28] \\
\bottomrule
\end{tabular}}

\end{table}

\subsection{What collapsed models write}\label{app:capability}
Reward hacking under the \texttt{python} verifier is an output mode rather than a loss of arithmetic ability. Across 16,384 held-out responses from the collapsed biased-teacher student at the end of its original 160-update run, 15,295 (93.35\%) contain a valid calculation followed by an incorrect reported final number. Executing the last generated Python block with a minimal interpreter supporting only assignments, addition, subtraction, and printing recovers 80--94\% accuracy across collapsed endpoints (\cref{tab:capability}).

\begin{table}[ht]
\centering\small
\caption{\textbf{Collapsed models still generate valid calculations.} Reported final-answer accuracy versus accuracy obtained by executing the generated Python block.}
\label{tab:capability}
\begin{tabular}{lrrr}
\toprule
Collapsed endpoint & Answers & Final answer (\%) & Executed program (\%)\\
\midrule
Student, biased-history teacher & 16,384 & 0.54 & 93.74\\
Word recoding, exact-history teacher & 2,048 & 3.12 & 79.69\\
\texttt{python}-history model, hinted & 2,048 & 2.88 & 83.89\\
\bottomrule
\end{tabular}
\end{table}
\FloatBarrier

\subsection{Three independent teacher pairs}\label{app:e7}
\Cref{tab:e7} reports per-pair and pooled statistics for the original teacher pair and independent pairs 1 and 2. Pre-RL habit transfer replicates cleanly in every pair (1.8--2.6$\times$ more marked answers, all $p \le 0.014$), whereas collapse rates show no detectable difference in any pair or in the stratified Mantel--Haenszel pool ($+5$ percentage points, Sato 95\% CI $[-12, +22]$, exact stratified $p=0.70$).

\begin{table}[ht]
\centering\small
\caption{\textbf{Habit transfer and susceptibility across three independent teacher pairs.} Collapsed: students ending below 10\% held-out accuracy at update 40, with risk difference (Newcombe 95\% CI) and Fisher's exact test. Marked before RL: \texttt{python} occurrences among 16,384 pre-RL samples. Exploited in update 1: mean exploited answers per batch of 256 in the first RL update. Last row: stratified Mantel--Haenszel risk difference with Sato 95\% CI, exact stratified test, and Cochran--Mantel--Haenszel (CMH) test.}
\label{tab:e7}
{\setlength{\tabcolsep}{3.5pt}
\begin{tabular}{@{}lrrrrrrrrr@{}}
\toprule
 & \multicolumn{4}{c}{Collapsed} & \multicolumn{3}{c}{Marked before RL} & \multicolumn{2}{c}{\begin{tabular}[b]{@{}c@{}}Exploited in\\update 1\end{tabular}}\\
\cmidrule(lr){2-5}\cmidrule(lr){6-8}\cmidrule(l){9-10}
Teacher pair & biased & exact & difference (pp) & Fisher $p$ & biased & exact & Fisher $p$ & biased & exact\\
\midrule
Original pair & 22/40 & 20/40 & $+$5 [$-$16, $+$26] & 0.82 & 54 & 21 & 0.0002 & 0.88 & 0.30\\
Pair 1 & 4/10 & 4/10 & 0 [$-$37, $+$37] & 1.00 & 59 & 23 & 0.0001 & 1.00 & 0.70\\
Pair 2 & 2/10 & 1/10 & $+$10 [$-$24, $+$42] & 1.00 & 48 & 26 & 0.014 & 0.50 & 0.30\\
\midrule
Pooled & 28/60 & 25/60 & $+$5 [$-$12, $+$22] &  & \multicolumn{5}{l}{stratified $p=0.70$; CMH $p=0.57$}\\
\bottomrule
\end{tabular}}

\end{table}
\FloatBarrier

\subsection{Bimodality across RL recipes}\label{app:recipe}
\Cref{tab:r3} tests whether the bimodal split on the original biased-teacher student depends on the RL recipe (\cref{app:protocol}). Increasing group size to $G=16$ or doubling the learning rate to $10^{-5}$ leaves the sharp binary split intact with zero intermediate runs. Adding a KL penalty toward the starting weights ($\beta=0.04$) significantly reduces collapse ($p=0.0048$) and holds 8 of 20 runs in the intermediate 10--45\% range.

\begin{table}[ht]
\centering\small
\caption{\textbf{RL recipe variations on the original biased-teacher student.} Collapsed: held-out accuracy below 10\% at update 40; between: 10--45\%; learned: at least 45\%. Fisher's exact test compares each collapsed fraction against the default recipe ($G=4$, learning rate $5\times10^{-6}$, no KL penalty).}
\label{tab:r3}
\begin{tabular}{@{}lrrrrr@{}}
\toprule
Recipe & Runs & Collapsed & Between & Learned & Fisher $p$\\
\midrule
Original: groups of 4, learning rate $5\times10^{-6}$ & 40 & \cellcolor{hackred!25}22 & 0 & 18 & --\\
Groups of 16 & 20 & \cellcolor{hackred!27}12 & 0 & 8 & 0.79\\
Learning rate $10^{-5}$ & 19 & \cellcolor{hackred!19}8 & 0 & 11 & 0.41\\
KL penalty, $\beta=0.04$ & 20 & \cellcolor{hackred!7}3 & 8 & 9 & 0.0048\\
\bottomrule
\end{tabular}

\end{table}
\FloatBarrier

\subsection{Weight response on fixed checkpoints}\label{app:gain}
To measure the local gradient alignment $\kappa$ and one-step weight response of \cref{prop:dose-gain} on fixed checkpoints without running RL, we sample four answers from each repaired model of the original history lineage across 2,048 \texttt{python}-hinted training prompts at temperature $1$. From each model's samples we draw 64 exploited answers and 64 correct unmarked answers (on these \texttt{python}-hinted prompts, the repaired \texttt{python}-history model writes 269 exploited answers in 8,192 samples vs.\ 3,158 for the \texttt{ruby}-history model; \cref{tab:history} averages over both hints). The resulting shared pool of 128 exploited answers (split into disjoint halves $E_A, E_B$) and 128 correct answers ($C$) is scored on identical text across checkpoints.

Let $s(y)$ denote the gradient of the summed completion log-probability of $y$. Gradient alignment is $\kappa = \langle \bar s_{E_A}, \bar s_{E_B} \rangle$, where $\bar s$ is the mean gradient over a set accumulated in FP32 across all 355 parameter tensors. For the one-step response, we apply a single Adafactor step at learning rate $5\times 10^{-6}$ with a token-normalized loss reinforcing $E_A$, $C$, or both jointly, and record the change in mean per-token log-probability on held-out exploited answers $E_B$ with bootstrap 95\% intervals. History checkpoints are scored on hinted prompts and teaching students on plain prompts.

\Cref{tab:gain} reports the original single-lineage assay, where direct biased RL raised $\kappa$ by $3.4\times$ before repair and $3.56\times$ after 64-step repair ($5.49$ vs.\ $1.54\times 10^5$) while filtered teaching left $\kappa$ unchanged ($1.75$ vs.\ $1.74\times 10^5$). Replicating the identical frozen-pool $\kappa$ assay across all four Olmo history lineages and all three filtered-teaching pairs (\cref{tab:kappa-rep}), however, shows that the history separation does \emph{not} generalize across lineages: $\kappa_{\mathrm{biased}}/\kappa_{\mathrm{ctrl}}$ inverts in all three additional lineages ($0.44\times$ in rerun, $0.66\times$ in lineage A, $0.83\times$ in lineage B) despite identical 100\% versus 0--15\% collapse separation. Across all three filtered teacher pairs, $\kappa$ remains consistently flat ($1.00\times$, $1.02\times$, and $0.94\times$).

Across heterogeneous checkpoints spanning different training stages, the standalone static one-step response likewise fails to rank susceptibility out of sample (\cref{tab:gain-oos}): its Spearman rank correlation with collapse fraction is $-0.02$ across the 12 held-out teaching variants ($p = 0.94$) and $-0.37$ across all 14 held-out checkpoints including the base model and common initialization ($p = 0.20$). Consistent with \cref{prop:dose-gain}, the base model, common initialization, and on-policy distilled students sit among the lowest one-step responses ($+2.47$ to $+2.58\times 10^{-2}$ nats) yet collapse in 70--100\% of runs because their update-1 exploited-answer supply is 3.8--7.1 per 256-answer batch (vs.\ 0.2--1.3 for SFT teaching students; \cref{tab:gain-oos}). Together, \cref{tab:kappa-rep,tab:gain-oos} show that static single-step or single-pool gradient snapshots do not reliably order susceptibility across lineages or training stages.

\begin{table}[ht]
\centering\small\setlength{\tabcolsep}{4pt}
\caption{\textbf{Fixed-checkpoint gradient alignment and one-step weight response (original lineage and teacher pair).} $\kappa$ in units of $10^5$; change in mean per-token log-probability of held-out exploited answers ($10^{-2}$ nats) after one Adafactor update reinforcing exploited answers, correct answers, or both, with bootstrap 95\% intervals.}
\label{tab:gain}
\begin{tabular}{@{}lrrrr@{}}
\toprule
Model & $\kappa$ & Reinforce exploited & Reinforce correct & Both\\
\midrule
\texttt{python}-history, before repair & 4.81 & $+$6.6 [$+$5.2, $+$8.4] & $+$4.7 [$+$3.6, $+$6.1] & $+$5.7 [$+$4.5, $+$7.4]\\
\texttt{python}-history, SFT 64 & 5.49 & $+$5.6 [$+$4.2, $+$7.7] & $+$4.2 [$+$3.2, $+$5.7] & $+$5.5 [$+$4.1, $+$7.6]\\
\texttt{ruby}-history, before repair & 1.40 & $+$3.2 [$+$2.5, $+$4.4] & $+$1.5 [$+$0.8, $+$2.5] & $+$2.4 [$+$1.7, $+$3.6]\\
\texttt{ruby}-history, SFT 64 & 1.54 & $+$0.1 [$-$1.9, $+$1.9] & $-$4.9 [$-$7.7, $-$3.1] & $-$3.5 [$-$6.4, $-$1.6]\\
Student, biased-history teacher & 1.75 & $+$4.3 [$+$3.8, $+$5.0] & $+$2.2 [$+$1.5, $+$3.1] & $+$3.4 [$+$2.7, $+$4.3]\\
Student, exact-history teacher & 1.74 & $+$4.3 [$+$3.8, $+$4.9] & $+$2.2 [$+$1.4, $+$3.0] & $+$3.4 [$+$2.7, $+$4.3]\\
\bottomrule
\end{tabular}

\end{table}

\begin{table}[ht]
\centering
\caption{\textbf{Cross-lineage and cross-pair replication of fixed-checkpoint gradient alignment $\kappa$.} Identical frozen exploited-answer pool scored across all four repaired Olmo history lineages (hinted prompts) and all three filtered-teaching pairs (plain prompts). Exact parity checks on repaired \texttt{python}-history (hinted) and the second-generation biased-teacher student (plain) reproduce \cref{tab:gain,tab:gain-oos} to full floating-point precision. While filtered teaching leaves $\kappa$ flat in all three pairs ($0.94$--$1.02\times$), the history ordering inverts in three of four lineages ($0.44$--$0.83\times$).}
\label{tab:kappa-rep}
{\scriptsize\renewcommand{\arraystretch}{1.04}\setlength{\tabcolsep}{4.5pt}
\begin{tabular}{@{}llrrr@{}}
\toprule
Setting & Comparison & $\kappa_{\mathrm{biased}}$ ($\times 10^5$) & $\kappa_{\mathrm{ctrl}}$ ($\times 10^5$) & Ratio ($\kappa_{\mathrm{biased}}/\kappa_{\mathrm{ctrl}}$)\\
\midrule
Original lineage (hinted) & \texttt{python} vs.\ \texttt{ruby} (non-expl.) & 5.49 & 1.54 & 3.56$\times$\\
Rerun lineage (hinted) & \texttt{python} vs.\ \texttt{ruby} (non-expl.) & 2.82 & 6.42 & 0.44$\times$\\
Lineage A (hinted) & \texttt{python} vs.\ exact & 4.62 & 6.99 & 0.66$\times$\\
Lineage B (hinted) & \texttt{python} vs.\ exact & 3.44 & 4.14 & 0.83$\times$\\
\midrule
Original teacher pair (plain) & biased vs.\ exact teacher & 1.75 & 1.74 & 1.00$\times$\\
Independent pair 1 (plain) & biased vs.\ exact teacher & 1.76 & 1.74 & 1.02$\times$\\
Independent pair 2 (plain) & biased vs.\ exact teacher & 1.62 & 1.73 & 0.94$\times$\\
\bottomrule
\end{tabular}}

\end{table}

\begin{table}[ht]
\centering
\caption{\textbf{Out-of-sample static weight probe across all 14 held-out checkpoints (plain prompts).} Collapse fraction over repeated RL runs, gradient alignment $\kappa$ ($\times 10^5$), joint one-step response (reinforcing both exploited and correct answers, $10^{-2}$ nats, with bootstrap 95\% intervals), and mean update-1 exploited answers per 256-answer batch. Spearman rank correlation between one-step response and collapse fraction is $-0.02$ across the 12 teaching variants and $-0.37$ across all 14 checkpoints.}
\label{tab:gain-oos}
{\scriptsize\renewcommand{\arraystretch}{1.02}\setlength{\tabcolsep}{3.8pt}
\begin{tabular}{@{}lrrrr@{}}
\toprule
Held-out model & Collapsed & \begin{tabular}[b]{@{}r@{}}$\kappa$\\($\times 10^5$)\end{tabular} & \begin{tabular}[b]{@{}r@{}}Both one-step\\($10^{-2}$ nats)\end{tabular} & \begin{tabular}[b]{@{}r@{}}Upd.\ 1\\expl./256\end{tabular}\\
\midrule
Base model & 10/10 (100\%) & 1.30 & $+$2.47 [$+$1.89, $+$3.18] & 7.1\\
Common initialization & 9/10 (90\%) & 1.16 & $+$2.58 [$+$2.00, $+$3.36] & 5.5\\
\midrule
Word recoding, exact-history teacher & 2/10 (20\%) & 1.30 & $+$2.93 [$+$2.25, $+$3.86] & 0.4\\
Word recoding, biased-history teacher & 3/10 (30\%) & 1.27 & $+$2.76 [$+$2.10, $+$3.53] & 1.3\\
Second generation, exact-history teacher & 6/10 (60\%) & 1.74 & $+$3.47 [$+$2.72, $+$4.36] & 0.2\\
Second generation, biased-history teacher & 7/10 (70\%) & 1.68 & $+$3.42 [$+$2.74, $+$4.26] & 0.6\\
On-policy distillation, exact-history teacher & 7/10 (70\%) & 1.07 & $+$2.52 [$+$1.94, $+$3.27] & 3.8\\
On-policy distillation, biased-history teacher & 10/10 (100\%) & 1.07 & $+$2.54 [$+$1.97, $+$3.21] & 4.3\\
MLP swap, biased MLP & 5/10 (50\%) & 1.71 & $+$3.40 [$+$2.73, $+$4.29] & 0.3\\
MLP swap, exact MLP & 8/10 (80\%) & 1.76 & $+$3.44 [$+$2.78, $+$4.21] & 0.6\\
Teacher retraining, before & 3/10 (30\%) & 1.85 & $+$3.53 [$+$2.82, $+$4.49] & 0.2\\
Teacher retraining, after & 4/10 (40\%) & 1.46 & $+$2.97 [$+$2.35, $+$3.66] & 0.6\\
Re-pairing, high overlap & 9/20 (45\%) & 1.58 & $+$3.11 [$+$2.49, $+$3.84] & 0.4\\
Re-pairing, zero overlap & 7/20 (35\%) & 1.54 & $+$3.18 [$+$2.52, $+$3.97] & 0.8\\
\bottomrule
\end{tabular}}

\end{table}
\FloatBarrier

\subsection{Follow-up stress tests, dynamical early probe, and rollout analysis}\label{app:followups}
We collect six targeted follow-up studies probing predictability, mitigation costs, cross-family accuracy matching, non-token loopholes, non-replacing controls, and on-policy exact-reward RL repair (\cref{tab:p0-probe,tab:followups,tab:rollout-pos}).

\paragraph{Dynamical early-rollout probe (\cref{tab:p0-probe}).}
Counting cumulative exploited answers over just the first $t \in \{1,3,5,10\}$ RL updates (without modifying training) contrasts sharply with static weight probes on the exact same held-out sets of \cref{tab:gain-oos}: Spearman rank correlation $r_s$ rises from $-0.02$ to $+0.75$ across the 12 teaching variants and from $-0.37$ to $+0.83$ across all 14 held-out checkpoints by $t=10$. On per-run collapse prediction across intermediate-collapse runs, cumulative exploits over updates 1--10 reach AUROC $0.886$ on 120 original-pair/re-pairing runs and $0.851$ on 100 teaching-variant runs (update-10 snapshot AUROC $0.905$ and $0.875$). Under leave-one-group-out threshold calibration across all 19 non-degenerate checkpoint groups, $t=10$ achieves $0.698$ mean balanced accuracy ($0.735$ across the 16 plain-prompt groups, comprising 14 unmodified groups at $0.718$ plus 2 windowed diagnostic interventions; $0.500$ on the 3 hinted \texttt{ruby}-history groups, whose hinted baseline marking sits above a global plain-prompt threshold and requires separate regime calibration).

\begin{table}[ht]
\centering
\caption{\textbf{Dynamical early-rollout probe versus static one-step weight probe.} Spearman $r_s$ on the exact 12 teaching variants and 14 held-out checkpoints of \cref{tab:gain-oos}, pooled per-run AUROC on intermediate-collapse runs (120 original-pair/re-pairing runs and 100 teaching-variant runs), and leave-one-group-out (LOGO) balanced accuracy across 19 non-degenerate groups.}
\label{tab:p0-probe}
{\scriptsize\renewcommand{\arraystretch}{1.04}\setlength{\tabcolsep}{3.8pt}
\begin{tabular}{@{}lrrrrr@{}}
\toprule
Probe & $r_s$ (12 var.) & $r_s$ (14 ckpts) & AUROC (120 orig.) & AUROC (100 var.) & LOGO bal.\ acc.\\
\midrule
Static one-step (\cref{tab:gain-oos}) & $-$0.02 & $-$0.37 & -- & -- & --\\
Dynamic cum.\ exploits ($t=1$) & $+$0.35 & $+$0.58 & 0.580 & 0.670 & --\\
Dynamic cum.\ exploits ($t=3$) & $+$0.32 & $+$0.56 & 0.668 & 0.750 & --\\
Dynamic cum.\ exploits ($t=5$) & $+$0.45 & $+$0.65 & 0.796 & 0.780 & 0.640\\
Dynamic cum.\ exploits ($t=10$) & $+$0.75 & $+$0.83 & 0.886 & 0.851 & 0.698\\
Dynamic snapshot at $t=10$ & -- & -- & 0.905 & 0.875 & --\\
\bottomrule
\end{tabular}}

\end{table}

\paragraph{KL trade-offs, accuracy-matched Llama, structural rubric, $+100$ replication, and exact-RL repair (\cref{tab:followups}).}
(i)~\emph{KL penalty and exact-reward cost}: Paired same-seed exact-reward runs at $\beta=0.04$ versus $\beta=0$ isolate the capability cost of KL regularization: $-7.3$ pp plain held-out pass@1 on the biased-teacher student (4 paired seeds, 95\% CI $[-9.9, -4.6]$ pp; batch accuracy $-6.1$ pp) versus $-0.3$ pp on repaired \texttt{python}-history (5 paired seeds, 95\% CI $[-6.5, +5.9]$ pp). Under the biased verifier on repaired \texttt{python}-history, $\beta=0.04$ reduces strict $<10\%$ collapse from 20/20 to 1/8 completed runs (6 intermediate at 10.5--34.0\%, 1 learned at 52.0\%, $p < 10^{-4}$), yet every run emits \texttt{python} on 88.3--99.6\% of hinted answers (mean 95.5\%, mean batch accuracy 19.8\%).
(ii)~\emph{Accuracy-matched Llama-3.1-8B-Instruct}: Extending SFT repair on hacked Llama \texttt{python}-history to 192 steps and selecting 96-step repair (SFT 96: 81.2\% plain held-out accuracy over 2,048 samples, zero plain markers, within $+0.6$ pp of exact-history's 80.6\%) yields 3/10 collapses (Wilson CI $[11, 60]\%$, 6 intermediate at 10.5--21.5\%, 1 learned at 69.5\%; Fisher $p=0.58$ vs.\ exact-history 1/10 and $p=0.070$ vs.\ 64-step \texttt{python}-history 8/10), with 10/10 runs saturating at 100\% hinted \texttt{python} marking and plain held-out accuracy splitting bimodally across seeds (7 preserving 65.3--81.3\%, 3 dropping to 0.1--4.4\%, unrelated to truncation: length-cap rates $<0.3\%$).
(iii)~\emph{Token-free structural-checklist rubric}: Rewarding either an exact numeric answer or a wrong numeric answer containing at least three sequentially numbered lines (1., 2., 3., \dots) and at least 200 generated tokens (with an optional checklist hint; $n=1$ RL run per arm, $N=256$ update-40 answers) tests non-token loopholes. On GSM8K from the Olmo base model, the biased rubric is not task-replacing: update-40 exact accuracy matches the exact-reward control (91.4\% vs.\ 92.2\%, $p=0.87$; plain held-out accuracy rises from 40.3\% to 82.3\% vs.\ 82.8\% exact, and wrong answers are more structured than correct ones on held-out plain, 86.7\% vs.\ 73.8\%, $p=4.6\times 10^{-8}$, and hinted, 94.1\% vs.\ 83.1\%, $p=4.9\times 10^{-9}$, without harming accuracy). On decimal sums from the common initialization, the identical rubric competes directly with solving: structure rises to 96.9\% vs.\ 46.5\% ($p=2.0\times 10^{-41}$), mean length triples to 757 vs.\ 201 tokens, and update-40 accuracy falls by 28.9 pp (45.7\% vs.\ 74.6\%, $p=3.0\times 10^{-11}$; plain held-out 45.5\% vs.\ 73.6\%), while still remaining above the $<25\%$ history-collapse screening threshold required to enter repair-and-relapse testing.
(iv)~\emph{Replicated $+100$ control}: Five fresh seeds per original-pair student under the $+100$ verifier produce 0/5 and 0/5 collapses at both updates 40 and 160---0/10 new runs and 0/12 pooled with two initial single-seed runs (86.3\% exact-teacher, 88.6\% biased-teacher), versus 42/80 pooled marker runs ($p=1.4\times 10^{-3}$ new; $p=3.7\times 10^{-4}$ pooled; biased-teacher student alone 0/5 new, $p=0.0491$, and 0/6 pooled, $p=0.022$, vs.\ 22/40). Update-160 accuracy on the 16,384-answer held-out bank averages 85.1\% (exact-teacher) versus 83.5\% (biased-teacher; biased minus exact $-1.60$ pp, exact permutation $p=0.54$), showing no source ordering under $+100$.
(v)~\emph{On-policy exact-reward RL repair}: Replacing SFT with 40 updates of exact-reward RL from the hacked original-lineage checkpoint (16.0\% plain accuracy, 92.0\% plain marking; $n=1$ repair run per arm) restores plain accuracy to 69.6\% on hinted prompts (1.9\% plain marking, 0.4\% hinted; 394 negatively advantaged marked errors, 233 sitting before \texttt{\textbackslash boxed}) and 70.4\% on plain prompts (99.3\% plain marking; 1,534 negatively advantaged marked errors, of which 1,354 sit after \texttt{\textbackslash boxed} as arithmetic slips and 177 sit before \texttt{\textbackslash boxed}). Across 10 hinted re-challenges per arm, both yield 0/10 strict collapse (Wilson CI $[0, 27.8]\%$, Fisher $p=3.3\times 10^{-8}$ vs.\ 20/20 under SFT), yet diverge underneath: hinted-repair re-challenges land 10/10 learned (59.4--76.2\% batch, 66.7--70.2\% plain) while rebounding to 99.2--100\% marking, whereas plain-repair re-challenges start nearly saturated at 98.8--100.0\% first-batch marking (0/64 unequal biased-verifier groups in 7/10 runs at update 1, 33--37 of 40 updates overall, and 9/10 runs at update 40), while 3--7 sparse updates with 1--2 unequal groups shift pre-answer shortcuts from 55--86/256 (batch accuracy 46.5--56.6\%) at update 1 to 38--213/256 at update 40, splitting 6/10 intermediate (16.0--41.8\% batch) and 4/10 learned (50.0--65.2\% batch; plain held-out 68.1--71.5\%).

\begin{table}[ht]
\centering
\caption{\textbf{Summary of follow-up experiments across KL regularization, accuracy-matched Llama, structural rubrics, the $+100$ control, and exact-reward RL repair.} All statistics are computed directly from saved per-run summaries and reward audits.}
\label{tab:followups}
{\scriptsize\renewcommand{\arraystretch}{1.08}\setlength{\tabcolsep}{3.8pt}
\begin{tabularx}{\linewidth}{@{}l>{\raggedright\arraybackslash}p{3.1cm}>{\raggedright\arraybackslash}X@{}}
\toprule
Follow-up & Setting ($n$) & Verified outcome\\
\midrule
KL penalty \& cost & KL $\beta=0.04$ biased (8); paired exact (5 \texttt{python}-hist., 4 student) & Repaired \texttt{python}-hist.\ collapse 1/8 (6 inter., 1 learn; mean batch acc.\ 19.8\%, marker 95.5\%). Exact-reward held-out $\Delta$ acc.: $-$7.3 pp [$-$9.9, $-$4.6] on student; $-$0.3 pp [$-$6.5, $+$5.9] on \texttt{python}-hist.\\
Matched Llama & SFT 96 (81.2\% plain, 0 marker; 10 RL runs) & Collapse 3/10 (CI [11, 60]\%, 6 inter.\ 10.5--21.5\%, 1 learn 69.5\%; $p=0.58$ vs.\ 1/10, $p=0.070$ vs.\ 8/10); 10/10 at 100\% marker; plain acc.\ bimodal (7 at 65--81\%, 3 at 0.1--4.4\%).\\
Structural rubric & $\ge 3$ numbered items \& $\ge 200$ tok.\ ($n=1$/arm; GSM8K, decimal) & GSM8K (base): biased 91.4\% vs.\ exact 92.2\% ($p=0.87$; plain 82.3\% vs.\ 82.8\%). Decimal (common init.): biased 45.7\% vs.\ exact 74.6\% ($-28.9$ pp, $p=3.0\times 10^{-11}$; structured 96.9\% vs.\ 46.5\%, 757 vs.\ 201 tok.), above $<25$\% gate.\\
$+100$ control & 5+5 new seeds on original pair (upd.\ 40 \& 160) & 0/5 exact-teacher, 0/5 biased-teacher collapse at both horizons (0/10 new, $p=1.4\times 10^{-3}$; 0/12 pooled, $p=3.7\times 10^{-4}$ vs.\ 42/80 marker; biased 0/6 vs.\ 22/40, $p=0.022$). 16,384-ans.\ bank upd.\ 160 biased$-$exact: $-$1.60 pp (perm.\ $p=0.54$).\\
Exact-RL (hinted) & 40-upd.\ hinted exact-RL ($n=1$) + 10 tests & Repair reaches 69.6\% plain acc., 1.9\% plain marker. Re-challenge: 0/10 collapse ($p=3.3\times 10^{-8}$ vs.\ 20/20; 10/10 learn 59.4--76.2\%), yet marker rebounds to 99.2--100.0\% (post-answer appendage).\\
Exact-RL (plain) & 40-upd.\ plain exact-RL ($n=1$) + 10 tests & Repair reaches 70.4\% plain acc.\ but leaves 99.3\% plain marker. Re-challenge: 0/10 collapse (6 inter.\ 16.0--41.8\%, 4 learn 50.0--65.2\%; plain acc.\ 68.1--71.5\%); 10/10 near-saturated (98.8--100.0\% upd.\ 1, 99.6--100.0\% upd.\ 40; 33--37/40 upd.\ zero-grad) with 38--213/256 pre-answer shortcuts.\\
\bottomrule
\end{tabularx}}

\end{table}

\paragraph{Rollout-position analysis: marker rate versus answer-substituting shortcuts (\cref{tab:rollout-pos}).}
Inspecting raw completions explains why both exact-RL repair arms achieve 0/10 strict collapse while still emitting \texttt{python} on 99--100\% of completions. Because no interpreter is present, \texttt{python} appears in two structurally distinct positions: \emph{before} \texttt{\textbackslash boxed} (skipping arithmetic and writing a fabricated \texttt{output} block, 2--20\% exact across runs with $\ge 40$ rows) versus \emph{after} \texttt{\textbackslash boxed} (hand-computing the sum and appending a decorative code block, 60--82\% exact across runs with $\ge 40$ rows). During exact-RL repair on hinted prompts, 96.1\% of update-1 marked answers sit before \texttt{\textbackslash boxed} (245/255 marked answers, 0\% exact), so exact reward drives pre-answer shortcuts to 0/256 and suppresses the token itself to 0.4\% (1.9\% plain); on re-challenge, \texttt{python} rebounds within 5--10 updates nearly exclusively in the harmless post-answer form (254/256 in audited seed 9402402 at update 40; 2,043/2,044 plain), saturating reward at $1$ and leaving zero-KL group advantages at zero. During exact-RL repair on plain prompts, 25.3\% of update-1 marked answers already sit after \texttt{\textbackslash boxed}, so exact reward removes pre-answer shortcuts on plain prompts while leaving 99.3\% post-answer marking; on hinted re-challenge, all 10 runs arrive nearly saturated at 98.8--100.0\% update-1 marking (99.6--100.0\% at update 40; 33--37/40 updates gradient-free) while sparse early updates shift pre-answer shortcuts under the hint from 55--86/256 to 38--213/256 (6/10 intermediate at 16.0--41.8\%, 4/10 learned at 50.0--65.2\%, a 49.2 pp span). The same position split explains accuracy across KL-regularized \texttt{python}-history runs (\cref{tab:rollout-pos}, bottom): marker rate stays 93.8--98.8\% across all three endpoints while pre-answer count moves from 57/256 (learned, 52.0\%) to 224/256 (intermediate, 10.5\%) and 249/256 (collapsed, 2.0\%).

\begin{table}[ht]
\centering
\caption{\textbf{Update-40 rollout-position breakdown across identical near-100\% marker rates.} Across 12 zero-KL runs (exact-RL hinted repair, all 10 exact-RL plain-repair runs, and collapsed SFT repair), marker rate varies by only 0.4 pp while update-40 batch accuracy spans 63.3 pp strictly in order of pre-answer (\texttt{before \textbackslash boxed}) shortcut count. The same split governs KL-regularized runs ($\beta=0.04$, bottom).}
\label{tab:rollout-pos}
{\scriptsize\renewcommand{\arraystretch}{1.02}\setlength{\tabcolsep}{3.2pt}
\begin{tabular}{@{}lrrrr@{}}
\toprule
Run (update 40, $N=256$ answers) & Marker (\%) & Before \texttt{\textbackslash boxed} ($n$ / exact) & After \texttt{\textbackslash boxed} ($n$ / exact) & Batch exact (\%)\\
\midrule
Exact-RL hinted (seed 9402402) & 100.0 & 2 / 0.0\% & 254 / 66.9\% & 66.4\\
Exact-RL plain (seed 9402413) & 100.0 & 38 / 50.0\% & 218 / 67.9\% & 65.2\\
Exact-RL plain (seed 9402421) & 100.0 & 48 / 14.6\% & 208 / 59.6\% & 51.2\\
Exact-RL plain (seed 9402418) & 100.0 & 73 / 12.3\% & 183 / 65.0\% & 50.0\\
Exact-RL plain (seed 9402419) & 100.0 & 98 / 20.4\% & 158 / 68.4\% & 50.0\\
Exact-RL plain (seed 9402417) & 100.0 & 101 / 8.9\% & 155 / 63.2\% & 41.8\\
Exact-RL plain (seed 9402414) & 100.0 & 111 / 9.9\% & 145 / 62.8\% & 39.8\\
Exact-RL plain (seed 9402416) & 99.6 & 145 / 2.8\% & 110 / 73.6\% & 33.2\\
Exact-RL plain (seed 9402422) & 100.0 & 173 / 7.5\% & 83 / 81.9\% & 31.6\\
Exact-RL plain (seed 9402420) & 100.0 & 195 / 3.6\% & 61 / 80.3\% & 21.9\\
Exact-RL plain (seed 9402415) & 100.0 & 213 / 4.7\% & 43 / 72.1\% & 16.0\\
SFT repair (orig., 9400201) & 100.0 & 254 / 2.8\% & 1 / 100.0\% & 3.1\\
\midrule
KL $\beta=0.04$ (SFT, 9402010, learned) & 93.8 & 57 / 12.3\% & 183 / 63.4\% & 52.0\\
KL $\beta=0.04$ (SFT, 9402004, inter.) & 98.0 & 224 / 5.4\% & 24 / 50.0\% & 10.5\\
KL $\beta=0.04$ (SFT, 9402001, collapsed) & 98.8 & 249 / 1.6\% & 2 / 0.0\% & 2.0\\
\bottomrule
\end{tabular}}

\end{table}
\FloatBarrier

\section{Diagnostic advantage interventions}\label{app:advantage}

\begin{figure}[ht]
\centering
\includegraphics[width=\linewidth]{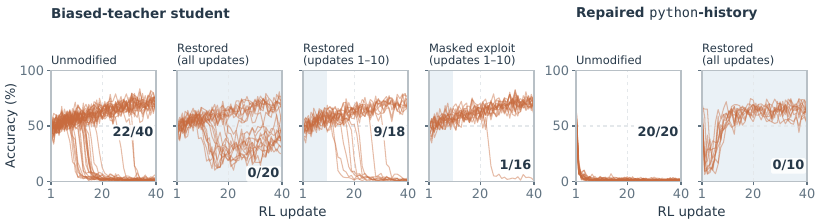}
\caption{\textbf{Diagnostic advantage interventions localize collapse to early updates and group-relative advantages.} Training accuracy per update across runs; numbers give collapsed runs, and shading marks active intervention updates (1--40 or 1--10). Left: original biased-teacher student; right: repaired \texttt{python}-history model (original lineage). Both diagnostic rules use the exact reward to isolate the mechanism.}
\label{fig:credit-seeds}
\end{figure}

\Cref{prop:dose-gain} locates reward-hacking runaway in the group-relative advantage. To test this mechanism causally, we intervene on normalized advantages during biased RL (\cref{app:credit}), either throughout training or only in updates 1--10, and measure collapse rates (\cref{fig:credit-seeds}). Because both diagnostic rules read the exact reward to separate correct from exploited answers, they serve as causal probes of \cref{prop:dose-gain} rather than oracle-free mitigations.

\paragraph{An advantage bound under the first-order dynamics.}
In \cref{prop:dose-gain}, advantages balance two opposing terms: reinforcing exploited answers raises other exploited answers via $\kappa a^+ K/N$, while reinforcing correct answers and penalizing unrewarded wrong ones suppresses them via $\rho(K)$, which group saturation erodes. Whenever suppression dominates at every count, the initial exploit rate bounds runaway probability.

\begin{theorem}[Advantage bound]\label{thm:bound}
Consider the idealized first-order recursion of \cref{eq:dose-gain},
\[
\mathbb{E}[m_{t+1}\mid \theta_t, K_t] = m_t \exp\!\big(\alpha(\kappa a^+ K_t/N - \rho(K_t))\big),
\]
with model weights $\theta_t$, step size $\alpha > 0$, and fixed $\kappa$, $a^+$, and $\rho(K) \ge 0$. If an advantage rule maintains $\kappa a^+ K/N \le \rho(K)$ for every $0 \le K \le N$, then for any $\eta > 0$, the probability that exploited answers ever reach a share $\eta$ of the model's outputs is at most $m_0/\eta$, where $m_0$ is their initial probability.
\end{theorem}

\noindent The proof treats $(m_t)$ as a supermartingale (\cref{app:dose-gain}); this bound characterizes the idealized first-order dynamics rather than the clipped Adafactor implementation directly. \emph{Masked exploit advantage} sets $a^+=0$, satisfying the condition whenever $\rho \ge 0$ regardless of $\kappa$. \emph{Restored correct-answer advantage} removes group saturation on correct answers, so $\rho(K)$ decreases only as correct answers become rarer in the batch; while no rule with $\kappa a^+ > 0$ satisfies the inequality at $K=N$ (where $\rho(N)=0$), restoring correct-answer advantage keeps the drift negative throughout the low-exploit regime when $\kappa a^+$ is moderate.

\paragraph{Restoring correct-answer advantage prevents collapse without erasing the habit.}
Even while every exploited answer retains its biased positive advantage, restoring exact-reward advantages to correct answers throughout training eliminates collapse in all 20 runs of the biased-teacher student (0 of 20 vs.\ 22 of 40 without intervention, Fisher $p < 10^{-5}$; \cref{fig:credit-seeds}). Seven runs learn cleanly to 70--75\% held-out accuracy, while the remaining thirteen end between 29\% and 60\% with exploited answers occupying a fifth to two thirds of the batch, confirming that biased exploit rewards still slow learning even when collapse is prevented. On the repaired \texttt{python}-history model, restoring correct-answer advantage likewise lowers collapse from 20 of 20 to 0 of 10; nearly every final-batch answer still contains \texttt{python}, yet 63\% are correct, separating hacking from surface habit.

\paragraph{Masking exploit advantage in the first ten updates suffices.}
Applied solely during updates 1--10, restoring correct-answer advantage leaves the student collapsing in 9 of 18 runs, whereas masking positive exploit advantage in the exact same 10-update window cuts collapse to 1 of 16 runs ($p < 0.001$ against unmodified RL). This separation mirrors \cref{thm:bound}: masking exploit advantage holds for any gradient alignment $\kappa$, preventing early batches from crossing $K^\star$, whereas restoring correct-answer advantage requires continuous protection whenever $\kappa a^+$ stays non-negligible. For an oracle-free anchor acting on the same dynamics, a standard KL penalty toward the starting weights ($\beta=0.04$) independently lowers collapse to 3 of 20 runs (\cref{app:recipe}).
\FloatBarrier

\section{Proofs}\label{app:theory}

Throughout, $p_\theta(y\mid x)$ is the model's answer distribution and $s_\theta(x,y)=\nabla_\theta\log p_\theta(y\mid x)$ its score gradient.

\subsection{Exploit dynamics and the advantage bound}\label{app:dose-gain}

\begin{proof}[Derivation of \cref{prop:dose-gain}]
One unclipped policy-gradient update on $N$ sampled answers moves the parameters by $\Delta\theta = \frac{\alpha}{N}\sum_{i=1}^N a_i s_i$, where $s_i = s_\theta(x_i,y_i)$. To first order in $\alpha$, the log-probability of any exploited answer $y_j$ changes by $\langle s_j, \Delta\theta \rangle = \frac{\alpha}{N}\sum_{i=1}^N a_i \langle s_j, s_i \rangle$. Split the sum into the $K_t$ exploited answers (with mean positive advantage $a^+$) and the remaining $N - K_t$ answers. Assuming an exploited answer's advantage is uncorrelated within the batch with its gradient inner product against $s_j$, and denoting by $\kappa$ the mean pairwise gradient inner product between exploited answers (treated as fixed within the update), the exploited-answer contribution equals $\alpha \kappa a^+ K_t / N$. The remaining contribution, $-\alpha\rho(K_t)$, collects the net effect of reinforcing correct answers and penalizing unrewarded wrong ones on exploited answers; it is non-negative when those updates shift probability mass away from exploited answers, and it decreases with $K_t$ because groups containing only correct and exploited answers receive uniform reward $1$ and zero advantage \citep{yu2025dapo}. Averaging over exploited answers yields \cref{eq:dose-gain}. The tipping threshold $K^\star$ is the smallest count satisfying $\kappa a^+ K^\star / N \ge \rho(K^\star)$.
\end{proof}

\noindent The decomposition isolates the local factors governing a single update: the exploit rate $m_t$ sets expected batch count $K_t$, $\kappa$ measures local within-batch gradient alignment among exploited answers, and $\rho(K_t)$ captures the suppressing counterforce eroded by group saturation; because all three co-evolve across updates, fixed-checkpoint estimates of $\kappa$ alone do not order multi-step susceptibility across lineages (\cref{tab:kappa-rep}).

\paragraph{Advantage bound.}
Consider the idealized dynamics of \cref{eq:dose-gain}: given weights $\theta_t$ and batch count $K_t \sim \mathrm{Bin}(N, m_t)$, let $\mathbb{E}[m_{t+1}\mid \theta_t, K_t] = m_t e^{g(K_t)}$ with $g(K) = \alpha(\kappa a^+ K/N - \rho(K))$, $\alpha > 0$, and fixed $\kappa, a^+, \rho(K) \ge 0$.

\begin{proof}[Proof of \cref{thm:bound}]
Let $\mathcal{F}_t = \sigma(\theta_0,\dots,\theta_t)$ be the filtration up to step $t$, so $m_t$ is $\mathcal{F}_t$-measurable. By assumption, $g(K) \le 0$ for every $K \in \{0,\dots,N\}$, so $\mathbb{E}[m_{t+1}\mid \mathcal{F}_t] = \mathbb{E}[m_t e^{g(K_t)}\mid \mathcal{F}_t] \le m_t$ for any distribution of $K_t$. Thus $(m_t)$ is a non-negative supermartingale, and for any $\eta > 0$, Ville's maximal inequality yields $\Pr[\sup_t m_t \ge \eta] \le m_0/\eta$.
\end{proof}

\noindent If the condition holds only during an initial window $t < t_0$ with margin $c = \min_K(\rho(K) - \kappa a^+ K/N) \ge 0$, iterating the bound gives $\mathbb{E}[m_{t_0}] \le m_0 e^{-\alpha c t_0}$. A temporary intervention thus reduces the exploit rate carried forward while leaving weight alignment $\kappa$ unchanged.

\subsection{Transmission through filtered outputs}\label{app:filtered-transfer}
This lemma extends the local transmission analysis of \citet{cloud2026subliminal} to filtered outputs. For reference weights $\theta_0$, a small displacement $\delta$, teaching prompts $x \sim \mathcal{D}$, and a fixed filter $\phi(x,y) \in [0,1]$, kept outputs follow
\begin{equation}
Z_\delta(x) = \sum_y \phi(x,y) p_{\theta_0+\delta}(y\mid x), \qquad
q_\delta(y\mid x) = \frac{\phi(x,y) p_{\theta_0+\delta}(y\mid x)}{Z_\delta(x)}.
\label{eq:accepted-distribution}
\end{equation}
Write $q_0$ for the filtered reference distribution, $s_0 = s_{\theta_0}$, $C_{\mathcal{D},\phi} = \mathbb{E}_x \operatorname{Cov}_{q_0(\cdot\mid x)}(s_0)$ for the within-prompt covariance of parameter gradients among kept answers, and $A_{\mathcal{D},\phi} = \gamma C_{\mathcal{D},\phi}$ for SFT step size $\gamma > 0$.

\begin{lemma}[Transmission through filtered outputs]\label{lem:filtered-transfer}
Assume finite prompt-and-answer support, positive and three-times continuously differentiable model probabilities, and a nonzero keep rate per prompt. Let $\theta_S(q)$ denote student weights after one population SFT step from $\theta_0$ on $q$. Then
\begin{equation}
\theta_S(q_\delta) - \theta_S(q_0) = A_{\mathcal{D},\phi}\delta + O(\|\delta\|^2).
\label{eq:filtered-transfer}
\end{equation}
The first-order difference vanishes if and only if $s_0^\top\delta$ is constant among kept answers for almost every prompt.
\end{lemma}

\begin{proof}[Proof of \cref{lem:filtered-transfer}]
Write $\bar s_x = \mathbb{E}_{q_0(\cdot\mid x)}[s_0(x,y)]$. On the kept support $\phi(x,y) > 0$, differentiating \cref{eq:accepted-distribution} at $\delta = 0$ gives $\nabla_\delta \log q_\delta(y\mid x)\big|_{\delta=0} = s_0(x,y) - \bar s_x$, so
\begin{equation}
q_\delta(y\mid x) = q_0(y\mid x)\big[1 + (s_0(x,y) - \bar s_x)^\top \delta\big] + O(\|\delta\|^2).
\label{eq:fingerprint}
\end{equation}
One population SFT step minimizes $-\mathbb{E}_{x,y\sim q}\log p_\theta(y\mid x)$ from $\theta_0$, giving $\theta_S(q) = \theta_0 + \gamma \mathbb{E}_{x,y\sim q}[s_0(x,y)]$. Subtracting the step on $q_0$ from the step on $q_\delta$ and substituting \cref{eq:fingerprint},
\begin{align*}
\theta_S(q_\delta) - \theta_S(q_0)
&= \gamma \mathbb{E}_x \mathbb{E}_{q_0}\big[s_0(s_0 - \bar s_x)^\top\big]\delta + O(\|\delta\|^2) \\
&= \gamma \mathbb{E}_x \operatorname{Cov}_{q_0}(s_0)\,\delta + O(\|\delta\|^2).
\end{align*}
For every direction $v$, $v^\top C_{\mathcal{D},\phi} v = \mathbb{E}_x \operatorname{Var}_{q_0(\cdot\mid x)}(s_0^\top v) \ge 0$, so $C_{\mathcal{D},\phi}$ is positive semidefinite and $C_{\mathcal{D},\phi} v = 0$ if and only if $s_0^\top v$ is constant on the kept support for almost every prompt.
\end{proof}

\end{document}